\documentclass[journal]{IEEEtranTIE}

\usepackage{graphicx}
\usepackage{cite}
\usepackage{picinpar}
\usepackage{amsmath,amsfonts,amssymb,amsthm}
\usepackage{bm}
\usepackage{array}
\usepackage{booktabs}
\usepackage{multirow}
\usepackage{algorithm}
\usepackage{algorithmic}
\usepackage{stfloats}
\usepackage{textcomp}
\usepackage{url}
\usepackage{colortbl}
\usepackage{color}
\usepackage[hidelinks]{hyperref}
\usepackage{epstopdf}

\begin{document}
\bstctlcite{IEEEexample:BSTcontrol}

% Title (uppercase and lowercase letters per IEEE TIE guidelines)
\title{Inverse Density Weighting for Degeneracy-Robust Point Cloud Registration in Information Imbalance Scenarios}

% Authors (IEEE TIE uses single-blind review)
\author{
	\vskip 1em
	Zhichao Gou,
	Mingyuan Wang,
	Fangtai Guo,
	Wenwu Lu,
	\\ Chen Peng,
	Jie Ding,
	Xuebo Zhang, \emph{Senior Member, IEEE},
	and Haiming Gao, \emph{Member, IEEE}

	\thanks{
		This work was supported by the National Natural Science Foundation of China under Grant 62303428. (Corresponding author: Haiming Gao.) Zhichao Gou (e-mail: zc-gou@zju.edu.cn), Haiming Gao (e-mail: ghm@zju.edu.cn), and Chen Peng are with the ZJU-Hangzhou Global Scientific and Technological Innovation Center, Zhejiang University, Hangzhou 311215, China; Mingyuan Wang and Wenwu Lu are with the College of Biosystems Engineering and Food Science, Zhejiang University, Hangzhou, China; Fangtai Guo is with Zhejiang Lab, Hangzhou, China; Jie Ding is with Qingdao VitalTech Intelligent Technology Co., Ltd.; Xuebo Zhang is with the Institute of Robotics and Automatic Information System, College of Artificial Intelligence, Nankai University, Tianjin, China.
	}
}

\maketitle

% ============================================================================
% ABSTRACT
% ============================================================================

\begin{abstract}
Point-to-plane registration becomes ill-conditioned in structured environments when anisotropic surface-normal distributions allow dense directions to dominate the information matrix. This paper proposes inverse density weighting (IDW), which estimates horizontal normal-direction density via dual-direction soft voting and assigns normalized inverse-density weights to rebalance directional contributions without auxiliary sensors or extra geometric constraints. Operating directly on the point-to-plane information metric, IDW unifies least-squares optimization (IDW-LIO-O) and information-form filtering (IDW-LIO-F), while a subvoxel-statistics normal estimator for IDW-LIO-F further stabilizes directional density estimation. Experiments on 16 public and self-collected sequences show that both realizations improve horizontal information conditioning and trajectory accuracy when weak directions retain sparse yet nonzero support, while preserving accuracy in balanced scenes and real-time performance. The source code is publicly available.
\end{abstract}


\markboth{IEEE TRANSACTIONS ON INDUSTRIAL ELECTRONICS}%
{}

% ============================================================================
% I. INTRODUCTION
% ============================================================================

% !TEX root = ../main_paper.tex
% ============================================================================
% SECTION I: INTRODUCTION
% ============================================================================

\section{Introduction}
\label{sec:intro}

\IEEEPARstart{L}{iDAR}--inertial odometry and simultaneous localization and mapping (SLAM) provide metric state estimates for mobile robots operating where GNSS is unavailable or unreliable. Their accuracy depends strongly on point-cloud registration, for which point-to-plane residuals are widely used because they exploit local surface geometry efficiently~\cite{8954799,10373046}. Modern optimization-based and filter-based systems, including LIO-SAM~\cite{shan2020lio}, FAST-LIO2~\cite{xu2022fastlio2}, and Super-LIO~\cite{wang2025superlio}, accumulate the residual Jacobians into an information matrix that determines how strongly each motion direction is constrained.

However, this formulation is vulnerable in information imbalance scenarios such as corridors and tunnels. Parallel walls and repetitive surfaces concentrate correspondences in a small set of normal directions. Consequently, densely represented directions dominate the information matrix, whereas translation along the corridor remains weakly constrained. The resulting eigenvalue imbalance amplifies the sensitivity of weak directions to measurement perturbations and limits covariance contraction in filtering frameworks. This information imbalance can cause small frame-to-frame errors to accumulate, eventually leading to tracking failure.

To resolve this directional dominance at its source, we propose IDW-LIO, a LiDAR--inertial odometry framework based on inverse density weighting (IDW) for information-imbalanced environments. Rather than relying on auxiliary sensors or explicit degeneracy switching, IDW weights correspondences inversely with horizontal normal density while preserving overall information scale. Because this reweighting acts directly on the point-to-plane information metric, it unifies optimization-based (IDW-LIO-O) and filter-based (IDW-LIO-F) pipelines, complemented by subvoxel normal estimation for voxel-mapped filtering. Across public and self-collected benchmarks, IDW-LIO improves horizontal conditioning and trajectory accuracy in information-imbalanced scenes while preserving balanced-scene performance and real-time efficiency. Our main contributions are:
\begin{enumerate}
    \item We propose an IDW strategy with dual-direction soft voting, interpolated weights, total-weight normalization, and a subvoxel-statistics normal estimator for IDW-LIO-F, rebalancing the information matrix without explicit degeneracy mitigation or external sensors.
    \item We derive a unified, estimator-agnostic IDW state-estimation formulation spanning both least-squares optimization and information-form filtering, demonstrating consistent gains across estimation paradigms.
    \item We conduct extensive evaluations on 16 public and self-collected sequences spanning diverse information-imbalanced and geometrically balanced environments.
    \item The source code is available at \url{https://michaelgou-cn.github.io/IDW-LIO/}.
\end{enumerate}

The remainder of this paper is organized as follows. Section~\ref{sec:related} reviews related work, and Section~\ref{sec:problem} formulates the information-imbalance problem. Section~\ref{sec:method} details the proposed IDW method, followed by theoretical analysis in Section~\ref{sec:theory} and experimental results in Section~\ref{sec:experiments}. Section~\ref{sec:conclusion} concludes the paper.

% ============================================================================
% II. RELATED WORK
% ============================================================================

% !TEX root = ../main_paper.tex
% ============================================================================
% SECTION II: RELATED WORK
% ============================================================================

\section{Related Work}
\label{sec:related}

This section reviews existing approaches related to point cloud registration quality and information imbalance handling, positioning our contribution within the literature.

\subsection{Point-to-Plane Registration in LiDAR Odometry}
\label{subsec:registration}

Point-to-plane Iterative Closest Point is widely used in LiDAR odometry for its accuracy and efficiency~\cite{8954799,10373046}. It minimizes point-to-plane residuals, while the resulting covariance-weighted information matrix characterizes the numerical sensitivity and directional constraints of pose estimation~\cite{10723766,zhang2016degeneracy}.

LiDAR odometry has evolved from feature-based registration, pioneered by LOAM~\cite{zhang2014loam} via parallel edge- and planar-feature odometry and mapping, to tightly coupled LiDAR--inertial estimation. Along this direction, LIO-SAM~\cite{shan2020lio} integrates IMU preintegration within factor-graph optimization, PGO-LIOM~\cite{shen2023pgoliom} employs parallel gradient-free optimization for resource-constrained platforms, and FAST-LIO2~\cite{xu2022fastlio2} adopts an IEKF for real-time estimation. Subsequent systems further target estimation bandwidth and mapping efficiency; to handle aggressive motion and IMU saturation, Point-LIO~\cite{he2023pointlio} performs point-wise updates and models IMU measurements as outputs. Meanwhile, Faster-LIO~\cite{bai2022fasterlio} and Super-LIO~\cite{wang2025superlio} accelerate mapping through parallel sparse and incremental voxel updates, and Li \textit{et al.}~\cite{li2026voxel} couple voxel search pruning with an iterative voxel-information filter. Similarly, iG-LIO~\cite{10380742} and R-VoxelMap~\cite{xi2026rvoxelmap} enhance voxel-level geometry through inertial-coupled GICP surface covariances and recursive plane fitting with outlier reuse, respectively. Beyond standard voxel-plane matching, ROLO-SLAM~\cite{wang2025roloslam} decouples rotation and translation via voxelized alignment on uneven terrain, while ERPoT~\cite{gao2025erpot} performs pose tracking using lightweight polygon maps and point-to-polygon matching.

These systems do not explicitly rebalance point-to-plane constraints according to the angular density of surface normals. In environments with anisotropic normal distributions, densely represented directions can dominate the information matrix and leave other directions weakly constrained.

\subsection{Information Imbalance Handling}
\label{subsec:imbalance_handling}

When information imbalance makes the information matrix ill-conditioned, many approaches inspect its spectrum and intervene along weak directions. Zhang \textit{et al.}~\cite{zhang2016degeneracy} systematically analyzed degeneracy in optimization-based state estimation, while LOAM identifies weak directions from small Hessian eigenvalues~\cite{zhang2014loam}. At the factor-graph level, NV-LIOM retains adjacent-keyframe factors with covariance derived from the normal distribution but rejects degenerate loop-closure factors~\cite{chung2024nvlio}. For scan registration, X-ICP classifies principal directions from scan-to-map correspondences, leaves non-localizable directions unchanged, and constrains updates along partially localizable directions using their informative correspondences~\cite{tuna2022xicp}. Adaptive-LIO analyzes rotational and translational information submatrices at both scan endpoints and uses their singular-value ratios to adapt frame segmentation, avoiding segmentation when observability is weak~\cite{zhao2025adaptivelio}. DCReg uses a Schur complement to decouple rotational and translational degeneracy, relates weak eigendirections to physical motions, and selectively stabilizes them with a preconditioner~\cite{hu2025dcreg}. In particle-filter SLAM, Li \textit{et al.}~\cite{li2025antidegeneracy} detect geometry feature-less degeneracy from particle distributions and apply adaptive resampling with hierarchical pose optimization; extending this direction, DOA~\cite{li2026doa} employs a deep reinforcement learning agent for adaptive pose compensation under severe degeneracy. These methods use explicit degeneracy assessment to adapt factors, frame segmentation, resampling, or pose compensation, while IDW continuously reweights measurements during information-matrix construction.

Other methods supplement weak geometric constraints with complementary sensors or external priors. Specifically, SuperLoc selectively introduces external priors along low-confidence directions~\cite{zhao2024superloc}. GIF-LIO~\cite{yao2026giflio} fuses LiDAR reflectance intensity with geometric residuals under degeneracy-constrained state estimation to stabilize tracking in corridors and tunnels. Liao \textit{et al.}~\cite{liao2025realtime} progressively increase the IMU contribution to pose fusion as a condition-number-based measure indicates more severe LiDAR degeneracy. Super Odometry further combines direction-aware sensor fusion, adaptive factor selection, and a learned inertial fallback~\cite{zhao2025resilient}. In tunnels, Leap-SLAM detects degeneracy from the LiDAR information matrix and introduces reflective-marker constraints from a leapfrogging beacon robot to stabilize the master robot~\cite{chen2026leap}. These methods rely on inertial or intensity cues, external priors, or cooperating robots to compensate for weak LiDAR geometry. IDW instead redistributes existing geometric LiDAR correspondences without introducing additional sensing modalities or external constraints.

More closely related to IDW are methods that adaptively weight geometric measurements. GenZ-ICP~\cite{lee2025genzicp} blends point-to-point and point-to-plane residuals using weights adapted to the local geometry. P2d-DO~\cite{chen2025p2d} normalizes point-to-distribution degeneracy factors and applies complementary weights derived from local Hessian eigenvalues in the EKF update. These weights characterize local degeneracy rather than rebalance the directional distribution. LA-LIO~\cite{huang2024lalio} partitions the normal sphere into angular cells, assigns area-to-population weights that favor sparsely represented directions, and maps them inversely to the ESKF observation covariance. However, it does not explicitly account for normals near cell boundaries, and its reported formulation is tied to the filter update. In contrast, IDW uses dual-direction soft voting and total-weight normalization to obtain smooth inverse-density weights, incorporates them directly into the point-to-plane information matrix, and applies the same formulation to both optimization- and filter-based estimators.

% ============================================================================
% III. PROBLEM FORMULATION
% ============================================================================

% !TEX root = ../main_paper.tex
% ============================================================================
% SECTION III: PROBLEM FORMULATION
% ============================================================================

\section{Problem Formulation}
\label{sec:problem}

This section presents the mathematical formulation of point-to-plane distance error and analyzes the problem arising from information imbalance.
\subsection{Information Matrix Formulation}
\label{subsec:information_matrix_formulation}

We adopt the point-to-plane model and right-multiplicative rotation
perturbation of FAST-LIO2~\cite{xu2022fastlio2}. For the $i^{\mathrm{th}}$ point $\boldsymbol{p}_i$ and its corresponding plane
$(\boldsymbol{n}_i,\boldsymbol{q}_i)$, the residual is
\begin{equation}
e_i
=
\boldsymbol{n}_i^{\top}
(\bar{\boldsymbol{R}}\boldsymbol{p}_i
+
\bar{\boldsymbol{t}}-\boldsymbol{q}_i),
\label{eq:point_to_plane_residual}
\end{equation}
where
$\bar{\boldsymbol{T}}
=(\bar{\boldsymbol{R}},\bar{\boldsymbol{t}})$
is the current estimate of the LiDAR pose. A local increment
$\delta\boldsymbol{x}
=[\delta\boldsymbol{\theta}^{\top},
\delta\boldsymbol{t}^{\top}]^{\top}$
is applied as
\begin{equation}
\boldsymbol{R}
=
\bar{\boldsymbol{R}}
\operatorname{Exp}(\delta\boldsymbol{\theta}),
\qquad
\boldsymbol{t}
=
\bar{\boldsymbol{t}}+\delta\boldsymbol{t}.
\label{eq:right_pose_perturbation}
\end{equation}
The residual is then linearized as
\begin{equation}
e_i(\delta\boldsymbol{x})
\approx e_i+\boldsymbol{J}_i\delta\boldsymbol{x},\quad
\boldsymbol{J}_i
=
\boldsymbol{n}_i^{\top}
\begin{bmatrix}
-\bar{\boldsymbol{R}}[\boldsymbol{p}_i]_{\times} & \boldsymbol{I}_3
\end{bmatrix},
\label{eq:linearized_point_to_plane_residual}
\end{equation}
where $\boldsymbol{J}_i\in\mathbb{R}^{1\times6}$. The first three
columns correspond to the rotational increment, whereas the last three
correspond to the translational increment.

Let $\mathcal{V}$ denote the set of valid point-to-plane correspondences
in the current point cloud, with $m=|\mathcal{V}|$. The residuals of the $m$ point-to-plane correspondences
are independent and have a common variance $\sigma^2$. The pose
increment is obtained by
\begin{equation}
\min_{\delta\boldsymbol{x}}
\frac{1}{2\sigma^2}
\sum_{i=1}^{m}
\left(
e_i+\boldsymbol{J}_i\delta\boldsymbol{x}
\right)^2.
\label{eq:least_squares}
\end{equation}
The corresponding Gauss--Newton system is
\begin{equation}
\boldsymbol{\Lambda}\delta\boldsymbol{x}
=-\boldsymbol{b},\quad
\boldsymbol{\Lambda}
=\frac{1}{\sigma^2}\!\sum_{i=1}^{m}
\boldsymbol{J}_i^{\top}\boldsymbol{J}_i,\quad
\boldsymbol{b}
=\frac{1}{\sigma^2}\!\sum_{i=1}^{m}
\boldsymbol{J}_i^{\top}e_i.
\label{eq:info_matrix}
\end{equation}
Each correspondence contributes
$\boldsymbol{\Lambda}_i
=
\boldsymbol{J}_i^{\top}\boldsymbol{J}_i/\sigma^2$.
Consequently, the eigenvalues and eigenvectors of
$\boldsymbol{\Lambda}$ characterize the directional
distribution of the geometric constraints.

\subsection{Directionally Imbalanced Information Matrix Analysis}
\label{subsec:info_analysis}
\begin{figure}[!t]
\centering
\includegraphics[width=\columnwidth]{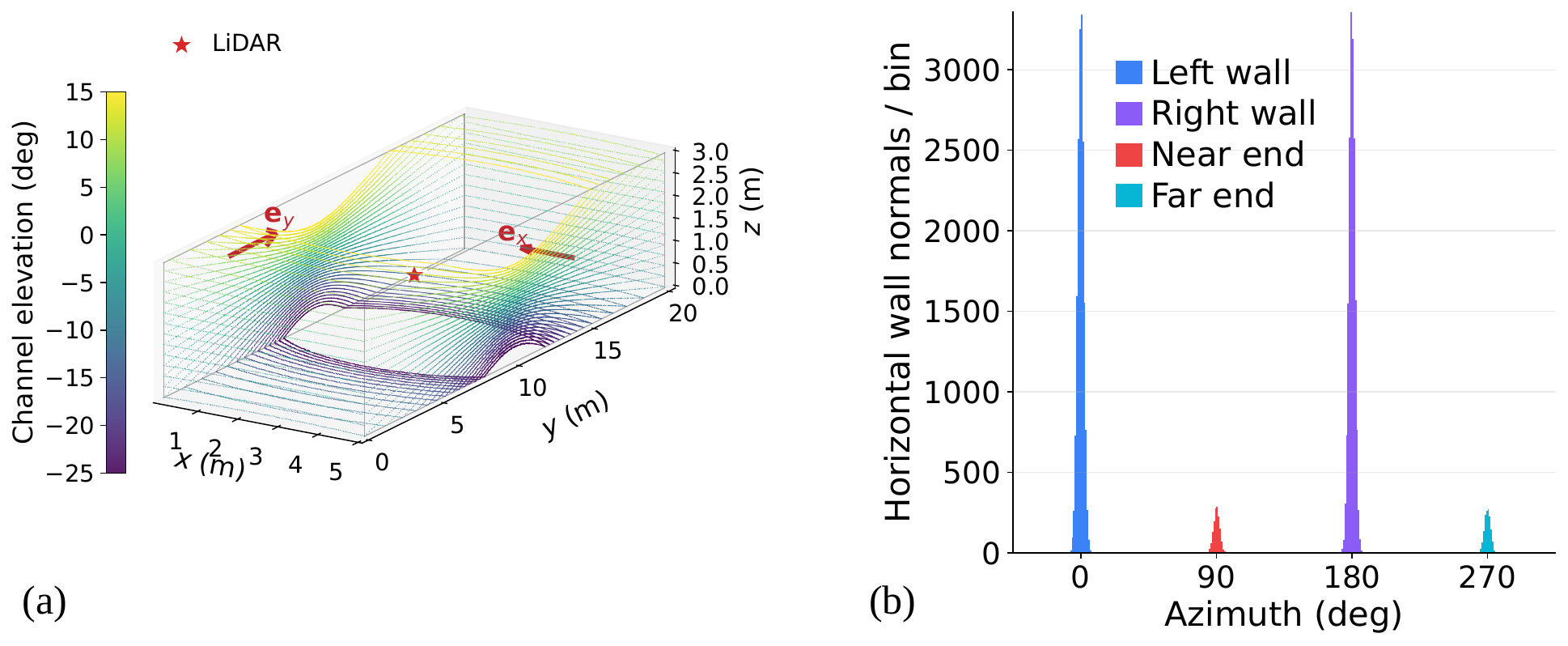}
\caption{Corridor sampling and horizontal normal-direction imbalance.
(a) Simulated scan of a 32-channel LiDAR in a 20~m corridor.
(b) Azimuth histogram of the projected vertical-wall normals. The
side-wall peaks dominate the end-wall peaks, revealing the imbalanced distribution.}
\label{fig:corridor_geometry}
\end{figure}

The information matrix in~\eqref{eq:info_matrix} accumulates the directional contribution of every point-to-plane correspondence. Under the ordering
$\delta\boldsymbol{x}=[\delta\boldsymbol{\theta}^{\top},
\delta\boldsymbol{t}^{\top}]^{\top}$, the fourth and fifth columns of
$\boldsymbol{J}_i$ correspond to the $x$- and $y$-translation
components, respectively. To isolate the effect of the normal distribution on horizontal translation, we consider the substate
$\delta\boldsymbol{t}_{xy}=[\delta x,\delta y]^{\top}$ and the plane
normal $\boldsymbol{n}_i=[n_{ix},n_{iy},n_{iz}]^{\top}$ introduced
in~\eqref{eq:point_to_plane_residual}. Selecting these columns yields
the horizontal normal vector $\boldsymbol{n}_i^{xy}=[n_{ix},n_{iy}]^{\top}$, and the horizontal translation block of the information matrix is
\begin{equation}
\boldsymbol{\Lambda}_{xy}
=\frac{1}{\sigma^2}\sum_{i=1}^{m}
\boldsymbol{n}_i^{xy}(\boldsymbol{n}_i^{xy})^{\top}.
\label{eq:horizontal_information}
\end{equation}

In planar-degenerate environments such as corridors, surface normal observations are often unevenly distributed across directions. Fig.~\ref{fig:corridor_geometry} provides an example of
this directional imbalance. The long side walls produce far more
returns than the end walls, so the lateral normal direction is densely
represented whereas the corridor-axis direction is sparse. The floor and
ceiling normals have zero horizontal components in the ideal case and
thus contribute no horizontal translation information. Because the
outer product in~\eqref{eq:horizontal_information} is invariant to the
sign of the normal, the antipodal peaks in
Fig.~\ref{fig:corridor_geometry}(b) represent the same information
direction. To expose the effect of directional density imbalance, we
adopt an idealized two-direction corridor model. After horizontal
projection, the wall normals are assumed to be unit vectors aligned
with $\pm\boldsymbol{e}_x$ or $\pm\boldsymbol{e}_y$, where
$\boldsymbol{e}_x=[1,0]^{\top}$ and
$\boldsymbol{e}_y=[0,1]^{\top}$. Hence,
$\boldsymbol{n}_i^{xy}\in
\{\pm\boldsymbol{e}_x,\pm\boldsymbol{e}_y\}$ under this model. Their
respective numbers of correspondences are denoted by $N_x$ and $N_y$.
Under uniform weighting, substituting the two groups into
\eqref{eq:horizontal_information} gives
\begin{equation}
\boldsymbol{\Lambda}_{xy}
=\frac{1}{\sigma^2}\bigl(
N_x\boldsymbol{e}_x\boldsymbol{e}_x^{\top}
+N_y\boldsymbol{e}_y\boldsymbol{e}_y^{\top}
\bigr)
=\frac{1}{\sigma^2}
\begin{bmatrix}
N_x & 0\\
0 & N_y
\end{bmatrix}.
\label{eq:info_2d}
\end{equation}
Its eigenvalues are $\lambda_x=N_x/\sigma^2$ and
$\lambda_y=N_y/\sigma^2$. Since $N_x\gg N_y$, the resulting relation
$\lambda_x\gg\lambda_y$ indicates that side-wall observations strongly
constrain lateral translation, whereas the sparse end-wall observations
provide weak information along the corridor axis. This pronounced
eigenvalue disparity substantially increases the condition number of
$\boldsymbol{\Lambda}_{xy}$, making the horizontal Gauss--Newton update
more sensitive to residual perturbations, particularly along the weakly
constrained corridor-axis direction.

% ============================================================================
% IV. PROPOSED METHOD
% ============================================================================

% !TEX root = ../main_paper.tex
% ============================================================================
% SECTION IV: PROPOSED METHOD
% ============================================================================

\section{Proposed Method}
\label{sec:method}

\begin{figure}[!t]
\centering
\includegraphics[width=\columnwidth]{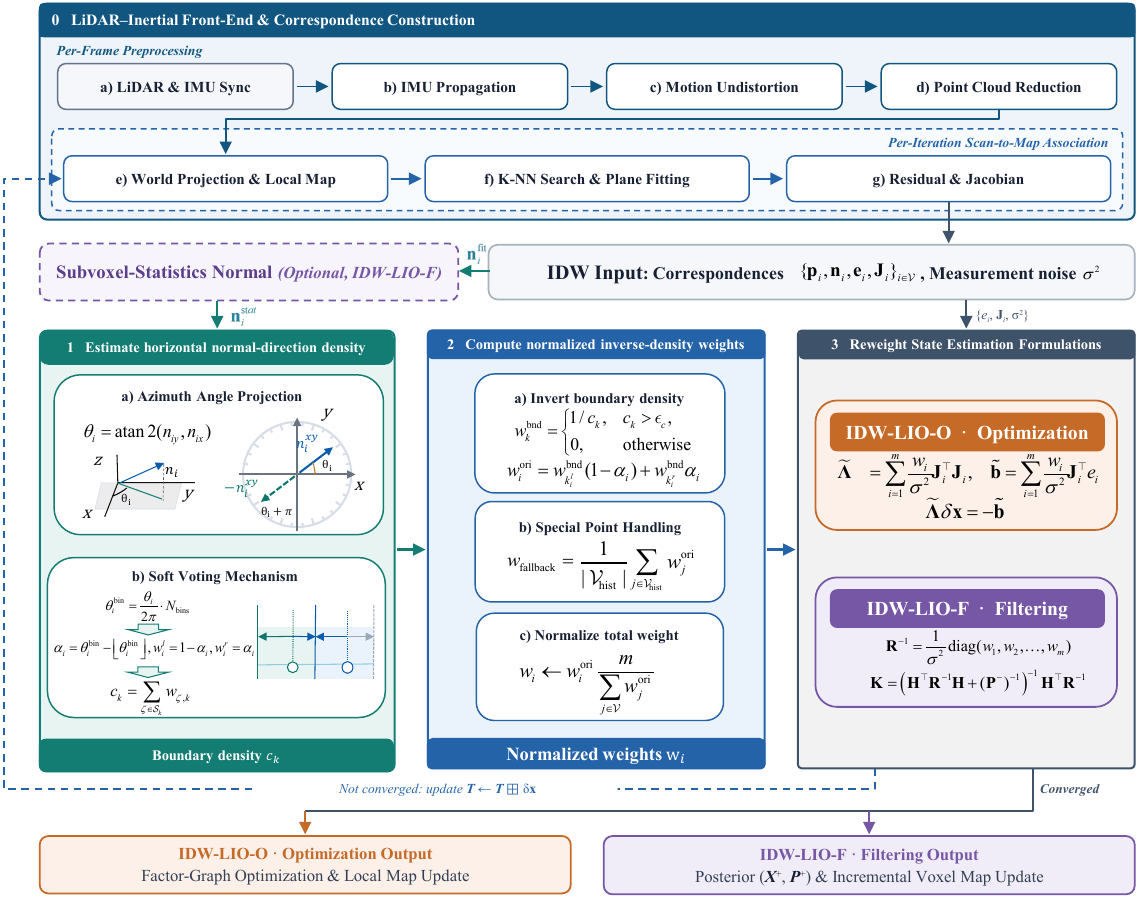}
\caption{Complete pipeline of the proposed IDW-LIO framework.}
\label{fig:pipeline}
\end{figure}

This section presents the inverse density weighting (IDW) strategy
underlying IDW-LIO to address the information imbalance identified in
Section~\ref{sec:problem}. The method comprises three stages: (1)
normal-vector statistics with soft voting, (2) inverse density weight
calculation, and (3) density-reweighted state estimation under both
nonlinear least-squares optimization (IDW-LIO-O) and information-form
filtering (IDW-LIO-F). Fig.~\ref{fig:pipeline} illustrates the complete
IDW pipeline across both estimation formulations. For the voxel-mapped IDW-LIO-F architecture, Section~\ref{subsec:voxel_normal} additionally presents an optional subvoxel-statistics normal estimation module that stabilizes directional density estimation without modifying the point-to-plane measurement equations.

\subsection{Normal Vector Statistics with Soft Voting}
\label{subsec:normal_stats}

\subsubsection{Azimuth Angle Projection}

For each normal vector $\boldsymbol{n}_i^{xy}
=[n_{ix},n_{iy}]^{\top}$, we compute the azimuth angle:
\begin{equation}
\theta_i = \operatorname{atan2}(n_{iy}, n_{ix}) \in [0, 2\pi).
\label{eq:azimuth}
\end{equation}
Since a plane has two opposite normal directions, we adopt a dual-direction soft voting mechanism to account for both $\theta_i$ and $\theta_i + \pi$. Computing the azimuth angles for all $m$ correspondences requires
$O(m)$ time. 

\subsubsection{Soft Voting Mechanism}

\begin{figure}[!t]
\centering
\includegraphics[width=0.78\columnwidth]{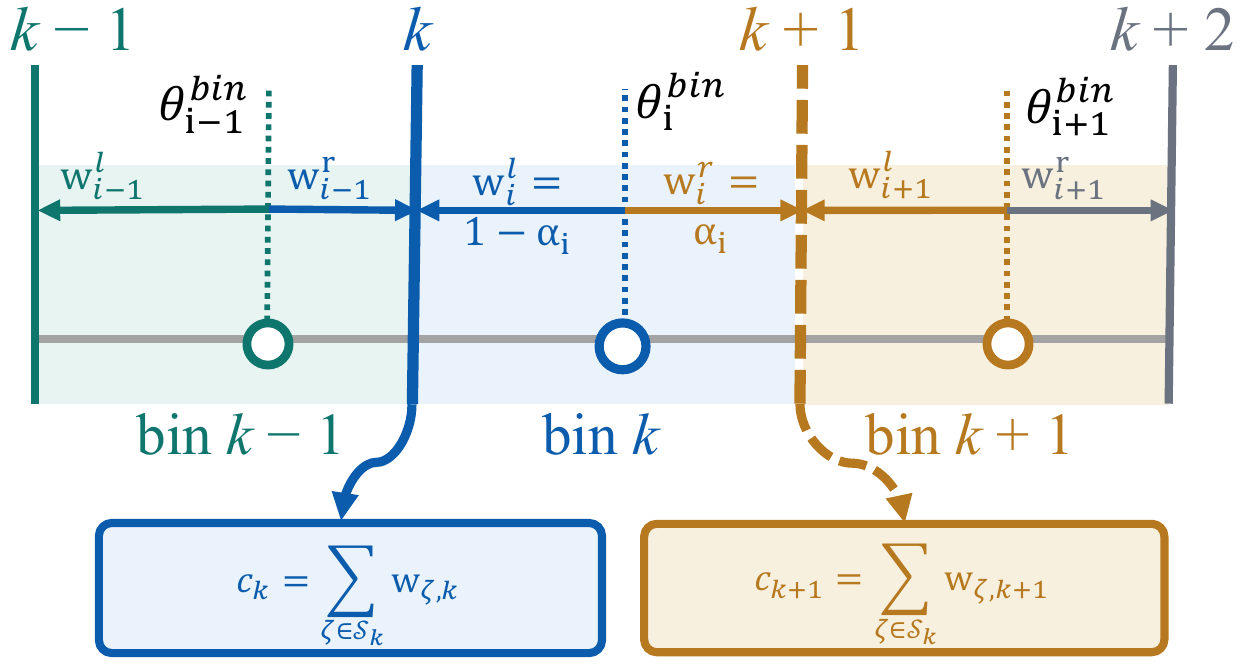}
\caption{Soft-voting mechanism. A point at
$\theta_i^{\mathrm{bin}}$ contributes $1-\alpha_i$ and $\alpha_i$ to its
left and right adjacent boundaries, respectively. The contributions from
all associated points are accumulated at each boundary.}
\label{fig:soft_weight}
\end{figure}

To mitigate hard-binning quantization, soft voting distributes each normal between adjacent boundaries of a histogram with $N_{\mathrm{bins}}$ bins, yielding the continuous bin index
\begin{equation}
\theta_i^{\mathrm{bin}} = \frac{\theta_i}{2\pi} \cdot N_{\mathrm{bins}}.
\label{eq:bin_index}
\end{equation}
Let $k_i^l = \lfloor\theta_i^{\mathrm{bin}}\rfloor$ and $k_i^r = (k_i^l + 1) \bmod N_{\mathrm{bins}}$ denote its left and right adjacent boundary indices. The fractional offset and corresponding voting weights are
\begin{equation}
\alpha_i = \theta_i^{\mathrm{bin}} - k_i^l,
\qquad w_i^l = 1 - \alpha_i,\quad w_i^r = \alpha_i.
\label{eq:soft_voting_weights}
\end{equation}
Accumulating the left and right contributions at each angular boundary $k \in \{0, \ldots, N_{\mathrm{bins}}-1\}$ gives
\begin{equation}
c_k = \sum_{i:\,k_i^l = k} w_i^l + \sum_{i:\,k_i^r = k} w_i^r.
\label{eq:boundary_count}
\end{equation}
Fig.~\ref{fig:soft_weight} illustrates how each point distributes its
contribution between the two adjacent boundaries.

This soft voting produces a smooth histogram that better represents the
underlying normal distribution. Because each correspondence contributes
to only two adjacent boundaries, histogram construction requires $O(m)$
time.

\subsection{Inverse Density Weight Calculation}
\label{subsec:weight_calc}

\subsubsection{Boundary Weight and Linear Interpolation}

Based on the accumulated boundary statistics, we compute the inverse
density weight for each point. For angular boundary $k$ with accumulated
contribution $c_k$, its inverse density weight is
\begin{equation}
w_k^{\text{bnd}}=
\begin{cases}
1/c_k, & c_k>\epsilon_c,\\
0, & \text{otherwise},
\end{cases}
\label{eq:boundary_weight}
\end{equation}
where $\epsilon_c$ is a sufficiently small positive threshold.

For point $i$ with continuous bin index $\theta_i^{\mathrm{bin}}$ and adjacent boundaries $(k_i^l, k_i^r)$,
the original weight is obtained by linearly interpolating the two adjacent boundary weights:
\begin{equation}
w_i^{\mathrm{ori}} = w_{k_i^l}^{\mathrm{bnd}} (1 - \alpha_i) + w_{k_i^r}^{\mathrm{bnd}} \alpha_i.
\label{eq:interp_weight}
\end{equation}

\subsubsection{Special Point Handling}

For each unit normal $\boldsymbol{n}_i=[n_{ix},n_{iy},n_{iz}]^{\top}$, define its
elevation as $\phi_i=\arcsin(n_{iz})$. From the set $\mathcal{V}$ of valid
correspondences, only
$\mathcal{V}_{\mathrm{hist}}=\{j\in\mathcal{V}\mid |\phi_j|<30^\circ\}$
is used to estimate the azimuthal orientation statistics, preventing
high-elevation normals from biasing the directional distribution.
Each remaining valid point receives the fallback weight
\begin{equation}
w_{\mathrm{fallback}}
=\frac{1}{|\mathcal{V}_{\mathrm{hist}}|}
\sum_{j\in\mathcal{V}_{\mathrm{hist}}} w_j^{\mathrm{ori}}.
\label{eq:fallback}
\end{equation}

\subsubsection{Total-Weight Normalization}
To control the overall scale of the reweighted objective while balancing directions, we normalize the weights over the valid-correspondence set $\mathcal{V}$:
\begin{equation}
w_i
\leftarrow
w_i^{\text{ori}}
\frac{m}
{\sum_{j\in\mathcal{V}}w_j^{\text{ori}}},
\qquad i\in\mathcal{V}.
\label{eq:global_norm}
\end{equation}

For a fixed number of bins, boundary-weight lookup, interpolation, fallback
assignment, and total-weight normalization each require at most one pass
over the correspondences. Hence, weight calculation has $O(m)$ time
complexity.

\subsection{IDW-Reweighted State Estimation Formulations}
\label{subsec:weighted_matrix}

Because IDW acts directly on the point-to-plane information metric, it admits a unified, estimator-agnostic formulation across both nonlinear least-squares optimization and information-form filtering.

\subsubsection{Weighted Nonlinear Least-Squares Formulation (IDW-LIO-O)}
Consistent with the point-to-plane formulation in~\eqref{eq:point_to_plane_residual}--\eqref{eq:least_squares}, IDW-LIO-O uses only planar surface correspondences during scan-to-map optimization. In optimization-based LiDAR--inertial estimation, incorporating the normalized inverse-density weights $w_i$ directly into the point-to-plane objective~\eqref{eq:least_squares} replaces the uniform residual contributions in~\eqref{eq:info_matrix} with a density-reweighted Gauss--Newton normal system at each linearization:
\begin{align}
\widetilde{\boldsymbol{\Lambda}} &= \sum_{i=1}^{m} \frac{w_i}{\sigma^2} \boldsymbol{J}_i^{\top} \boldsymbol{J}_i, \quad
\widetilde{\boldsymbol{b}} = \sum_{i=1}^{m} \frac{w_i}{\sigma^2} \boldsymbol{J}_i^{\top} e_i.
\label{eq:weighted_system}
\end{align}
Solving $\widetilde{\boldsymbol{\Lambda}}\,\delta\boldsymbol{x}=-\widetilde{\boldsymbol{b}}$ yields the reweighted pose increment for scan-to-map registration within a factor-graph optimization backend. Forming $\widetilde{\boldsymbol{\Lambda}}$ and $\widetilde{\boldsymbol{b}}$ remains $O(m)$ and does not alter the dominant $O(m\log n)$ nearest-neighbor search cost over a target map of $n$ points.

\subsubsection{Information-Form Filtering Formulation (IDW-LIO-F)}
In iterated extended Kalman filtering, uniform point-to-plane noise assumes an isotropic measurement covariance $\boldsymbol{R}=\sigma^2\boldsymbol{I}\in\mathbb{R}^{m\times m}$. Under IDW, directional rebalancing corresponds to an anisotropy-aware measurement precision matrix
\begin{equation}
\boldsymbol{R}^{-1} = \frac{1}{\sigma^2} \operatorname{diag}(w_1, w_2, \ldots, w_m),
\label{eq:filter_cov_weighted}
\end{equation}
where each $w_i$ scales the information contribution of the corresponding point-to-plane residual. Stacking the individual row Jacobians $\boldsymbol{J}_i$ gives $\boldsymbol{H}\in\mathbb{R}^{m\times6}$, yielding the information-form Kalman gain
\begin{equation}
\boldsymbol{K} = \left( \boldsymbol{H}^{\top} \boldsymbol{R}^{-1} \boldsymbol{H} + (\boldsymbol{P}^{-})^{-1} \right)^{-1} \boldsymbol{H}^{\top} \boldsymbol{R}^{-1},
\label{eq:kalman_gain}
\end{equation}
where $\boldsymbol{P}^{-}\in\mathbb{R}^{6\times6}$ denotes the prior pose covariance before the current LiDAR update. Constructing the diagonal precision matrix requires $O(m)$ time.

\subsection{Subvoxel-Statistics Normal Estimation for IDW-LIO-F}
\label{subsec:voxel_normal}

In IDW-LIO-F, the incremental octree-voxel map hashes parent voxels of resolution $r$, each partitioned into $2 \times 2 \times 2$ octant subvoxels of side length $r/2$. To accelerate $5$-nearest-neighbor ($5$-NN) correspondence search, each subvoxel retains a single representative point updated via capped incremental averaging over at most $20$ nearby samples. By default, each correspondence uses its local $5$-NN plane fit $(\boldsymbol{n}_i^{\mathrm{fit}}, \boldsymbol{q}_i)$ for both the point-to-plane residual~\eqref{eq:point_to_plane_residual} and the IDW directional statistics in Section~\ref{subsec:normal_stats}. However, $5$-NN plane fits over capped representative points can fluctuate across scans or near geometric edges and sparse regions, introducing angular jitter into the azimuthal histogram and the elevation partition $\mathcal{V}_{\mathrm{hist}}$.

\begin{figure}[!t]
\centering
\includegraphics[width=0.68\columnwidth]{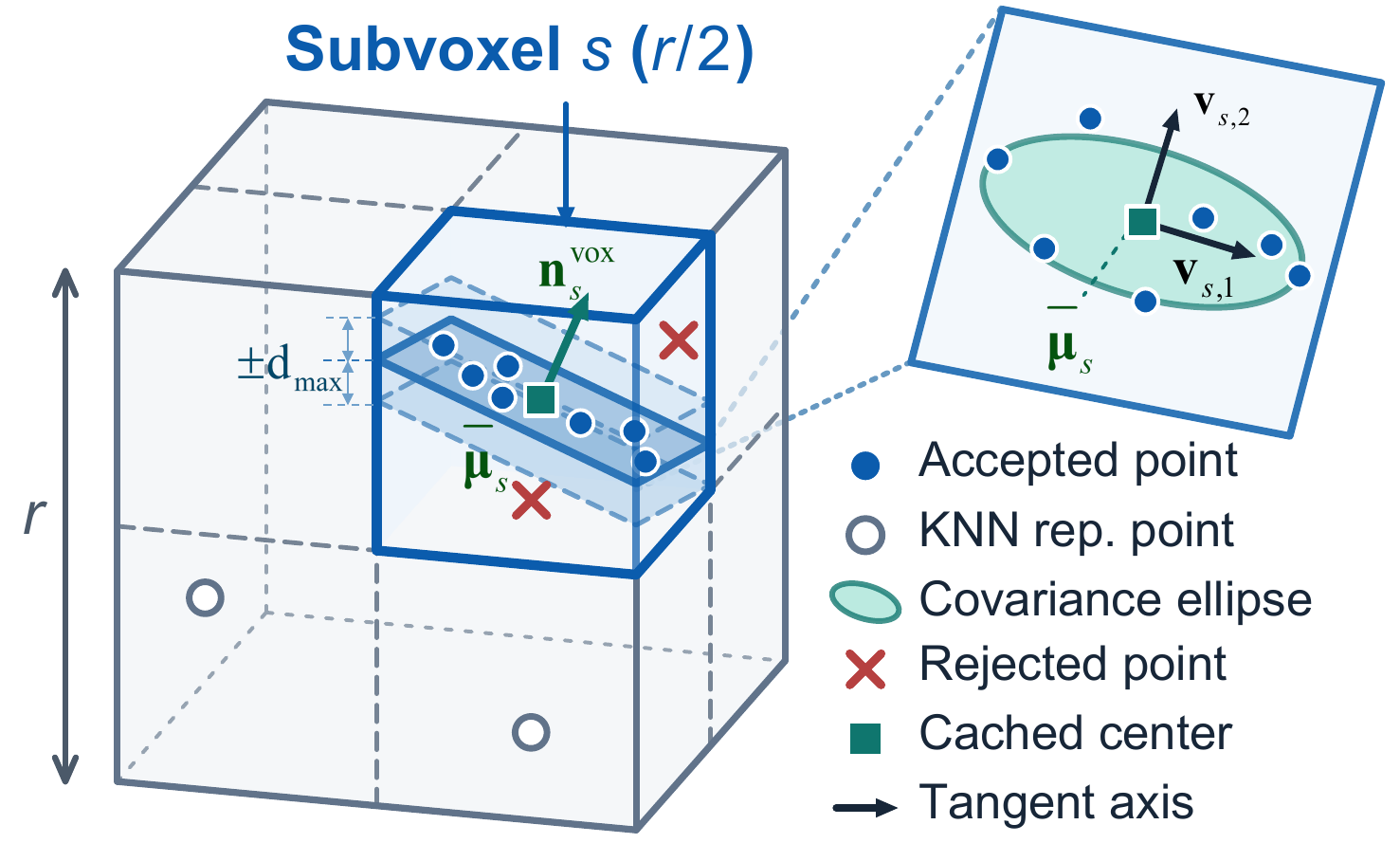}
\caption{Subvoxel-statistics normal estimation for IDW-LIO-F. Within each subvoxel $s$ of size $r/2$, registered world points inside the fixed $\pm d_{\max}$ slab update Welford moments $(N_s, \boldsymbol{\mu}_s, \boldsymbol{M}_s)$ independently of the $20$-point KNN representative cap.}
\label{fig:voxel_normal}
\end{figure}

To stabilize directional density estimation without perturbing local registration geometry, we introduce an optional subvoxel-statistics normal estimator. Crucially, it decouples IDW histogram normal estimation from scan-matching linearization. The point-to-plane residual $e_i$ and Jacobian $\boldsymbol{J}_i$ always retain the local $5$-NN fitted plane $(\boldsymbol{n}_i^{\mathrm{fit}}, \boldsymbol{q}_i)$, whereas the elevation screening and azimuthal soft voting in Stages~1--2 query a cached subvoxel normal $\boldsymbol{n}_s^{\mathrm{vox}}$ with deterministic fallback to $\boldsymbol{n}_i^{\mathrm{fit}}$, as illustrated in Fig.~\ref{fig:voxel_normal}.

\subsubsection{Distance-Gated Incremental Moment Accumulation}

Each populated subvoxel $s$ allocates an online statistics accumulator that maintains the accepted point count $N_s$, sample mean $\boldsymbol{\mu}_s \in \mathbb{R}^3$, and centered second-moment matrix $\boldsymbol{M}_s \in \mathbb{R}^{3\times 3}$ over registered world-frame map points $\boldsymbol{p}^{\mathrm{w}} = \bar{\boldsymbol{R}}\boldsymbol{p} + \bar{\boldsymbol{t}}$ inserted after state updates. If subvoxel $s$ already holds a valid cached plane $(\bar{\boldsymbol{\mu}}_s, \boldsymbol{n}_s^{\mathrm{vox}})$ from the prior batch refresh, an incoming point $\boldsymbol{p}^{\mathrm{w}}$ is rejected from updating the statistics if its orthogonal distance to the cached plane exceeds a fixed gate $|(\boldsymbol{n}_s^{\mathrm{vox}})^{\top}(\boldsymbol{p}^{\mathrm{w}} - \bar{\boldsymbol{\mu}}_s)| > d_{\max}$ ($d_{\max} = 0.1~\mathrm{m}$). Holding $(\bar{\boldsymbol{\mu}}_s, \boldsymbol{n}_s^{\mathrm{vox}})$ fixed throughout each scan-insertion batch keeps this gate independent of point ordering within the scan. Each accepted $k$-th point $\boldsymbol{p}_k^{\mathrm{w}}$ updates the statistics via Welford's online recursion with $\boldsymbol{\delta}_k = \boldsymbol{p}_k^{\mathrm{w}} - \boldsymbol{\mu}_{s,k-1}$ and $\boldsymbol{\mu}_{s,k} = \boldsymbol{\mu}_{s,k-1} + \boldsymbol{\delta}_k/k$, yielding
\begin{equation}
\boldsymbol{M}_{s,k} = \boldsymbol{M}_{s,k-1} + \boldsymbol{\delta}_k\bigl(\boldsymbol{p}_k^{\mathrm{w}} - \boldsymbol{\mu}_{s,k}\bigr)^{\top}.
\label{eq:welford_subvoxel}
\end{equation}

\subsubsection{Batch Covariance Refresh}

Once per map-insertion batch, each touched surviving subvoxel updates its cached normal. Once the accepted point count reaches $N_s \ge N_{\min}$, we form the symmetrized sample covariance matrix $\boldsymbol{C}_s = (\boldsymbol{M}_s + \boldsymbol{M}_s^{\top})/(2 N_s)$ and compute its eigendecomposition $\boldsymbol{C}_s = \sum_{j=0}^{2}\lambda_{s,j}\boldsymbol{v}_{s,j}\boldsymbol{v}_{s,j}^{\top}$ with ordered eigenvalues $\lambda_{s,0} \le \lambda_{s,1} \le \lambda_{s,2}$ and orthonormal eigenvectors $\{\boldsymbol{v}_{s,0}$, $\boldsymbol{v}_{s,1}$, $\boldsymbol{v}_{s,2}\}$, verifying eigensolver convergence and numerical non-negativity. When these checks pass, the subvoxel caches the unit normal $\boldsymbol{n}_s^{\mathrm{vox}} = \boldsymbol{v}_{s,0}$ and the plane center $\bar{\boldsymbol{\mu}}_s = \boldsymbol{\mu}_s$.

\subsubsection{Query Validation and Deterministic Fallback}

During observation-refresh iterations in IDW-LIO-F, each valid correspondence $(\boldsymbol{p}_i^{\mathrm{w}}, \boldsymbol{n}_i^{\mathrm{fit}})$ queries its enclosing subvoxel $s$. Accepting $\boldsymbol{n}_s^{\mathrm{vox}}$ requires a valid cached plane, finite query and fitted-normal inputs, and satisfaction of the same fixed distance gate $|(\boldsymbol{n}_s^{\mathrm{vox}})^{\top}(\boldsymbol{p}_i^{\mathrm{w}} - \bar{\boldsymbol{\mu}}_s)| \le d_{\max}$. Accordingly, we set $\boldsymbol{n}_i^{\mathrm{stat}} = \boldsymbol{n}_s^{\mathrm{vox}}$ when all checks pass and fall back to $\boldsymbol{n}_i^{\mathrm{fit}}$ otherwise. The selected normal $\boldsymbol{n}_i^{\mathrm{stat}}$ is used solely for IDW's elevation check and soft-voting histogram, while rejected queries keep the correspondence active in $\mathcal{V}$ with unchanged residual $e_i$ and Jacobian $\boldsymbol{J}_i$.

Moment updates and queries each take $O(1)$ time per point, with one $3\times 3$ eigendecomposition per updated subvoxel per scan. Thus, per-frame IDW weighting remains $O(m)$ within the $O(m\log n)$ nearest-neighbor search.

\section{Theoretical Analysis}
\label{sec:theory}

This section analyzes how IDW changes the local curvature of the reweighted normal equations and interprets the resulting covariance under the adopted weighting model.

\subsection{Information Matrix Conditioning Improvement}
\label{subsec:conditioning}

Under the idealized corridor model
in~\eqref{eq:info_2d}, assigning the IDW method
$w_x=\gamma/N_x$ and $w_y=\gamma/N_y$ to the two normal groups, with
$\gamma$ denoting a normalization factor, gives
\begin{equation}
\begin{aligned}
\tilde{\boldsymbol{\Lambda}}_{xy}
&=\frac{1}{\sigma^2}
\left(
w_xN_x\boldsymbol{e}_x\boldsymbol{e}_x^{\top}
+w_yN_y\boldsymbol{e}_y\boldsymbol{e}_y^{\top}
\right)
=\frac{\gamma}{\sigma^2}\boldsymbol{I}_2.
\end{aligned}
\label{eq:weighted_2d}
\end{equation}
Thus, $\tilde{\lambda}_x=\tilde{\lambda}_y=\gamma/\sigma^2$ and
$\kappa(\tilde{\boldsymbol{\Lambda}}_{xy})=1$. Hence, inverse density weighting removes the dependence
of the horizontal information ratio on directional sample counts when
both directions have nonzero geometric support.

\subsection{Optimization Analysis}
\label{subsec:optimization}

Under the idealized corridor model in~\eqref{eq:weighted_2d}, the solver applies the same scaling to the lateral and
longitudinal gradient components. In practical registration, a pose increment $\delta\boldsymbol{x}$
can affect both side-wall and end-wall residuals. In the two-group model,
we partition the sum of squared residuals in~\eqref{eq:least_squares}
into the side-wall group $\mathcal{I}_x$ and the end-wall group $\mathcal{I}_y$.
Dividing each group sum by its correspondence count $N_d=|\mathcal{I}_d|$,
with $d\in\{x,y\}$, gives the mean squared residual
\begin{equation}
E_d(\delta\boldsymbol{x})
= \frac{1}{N_d}\sum_{i\in\mathcal{I}_d}
  \left(e_i+\boldsymbol{J}_i\delta\boldsymbol{x}\right)^2.
\label{eq:directional_mean_loss}
\end{equation}
Each group thus contributes $N_d E_d/(2\sigma^2)$ to the objective
in~\eqref{eq:least_squares}. Applying uniform weights or the ideal
inverse-density weights $w_d=\gamma/N_d$ gives, respectively,
\begin{align}
L_{\mathrm{unif}}(\delta\boldsymbol{x})
&= \frac{N_x E_x(\delta\boldsymbol{x})
        +N_y E_y(\delta\boldsymbol{x})}{2\sigma^2}, \\
L_{\mathrm{IDW}}(\delta\boldsymbol{x})
&= \frac{\gamma}{2\sigma^2}
   \bigl(E_x(\delta\boldsymbol{x})+E_y(\delta\boldsymbol{x})\bigr).
\label{eq:idw_group_objective}
\end{align}
When $N_x \gg N_y$, the uniform objective assigns $N_x/N_y$ times
as much weight to a given reduction in the side-wall mean squared
residual as to the same reduction in the end-wall mean squared
residual. IDW gives the two reductions equal weight in this grouped
model. When the groups favor different pose corrections and the
sparse end-wall observations reliably constrain longitudinal motion,
this redistribution mitigates longitudinal registration error.

\subsection{Kalman Filter Covariance Analysis}
\label{subsec:kalman}

To examine the effect of IDW on the filter update, consider the reduced
horizontal-translation model associated with~\eqref{eq:info_2d}. This
two-state analysis omits coupling to the remaining state variables.
Let $\boldsymbol{J}_{xy}\in\mathbb{R}^{m\times2}$
stack the horizontal Jacobians of the $m$ point-to-plane residuals. With
the weighted inverse measurement covariance in~\eqref{eq:filter_cov_weighted},
their contribution to the horizontal information matrix is
$\widetilde{\boldsymbol{\Lambda}}_{xy}
=\boldsymbol{J}_{xy}^{\top}\boldsymbol{R}^{-1}\boldsymbol{J}_{xy}$.
The information-form update adds this measurement contribution to the
prior precision:
\begin{equation}
\widetilde{\boldsymbol{P}}_{xy}^{+}
=
\left((\boldsymbol{P}_{xy}^{-})^{-1}
+\widetilde{\boldsymbol{\Lambda}}_{xy}\right)^{-1}.
\label{eq:kalman_info_form}
\end{equation}
Here, $\boldsymbol{P}_{xy}^{-}$ denotes the prior horizontal covariance, and
$\widetilde{\boldsymbol{P}}_{xy}^{+}$ denotes the nominal posterior
horizontal covariance under the adopted weighted measurement model. To isolate the directional effect
of the measurements, assume the isotropic prior
$\boldsymbol{P}_{xy}^{-}=\sigma_p^2\boldsymbol{I}_2$ and decompose
the weighted measurement information as
$\widetilde{\boldsymbol{\Lambda}}_{xy}
=\boldsymbol{V}_{xy}\operatorname{diag}
(\widetilde{\lambda}_x,\widetilde{\lambda}_y)
\boldsymbol{V}_{xy}^{\top}$. Since the isotropic prior has the same
precision in every horizontal direction, the columns of
$\boldsymbol{V}_{xy}$ also diagonalize the posterior covariance. Thus,
\begin{equation}
\widetilde{\boldsymbol{P}}_{xy}^{+}
=
\boldsymbol{V}_{xy}\operatorname{diag}_{d\in\{x,y\}}\left(
\frac{\sigma_p^2}{1+\sigma_p^2\widetilde{\lambda}_d}
\right)\boldsymbol{V}_{xy}^{\top}.
\label{eq:posterior_eigen}
\end{equation}
Each posterior variance therefore depends on the corresponding
measurement-information eigenvalue rather than on the eigenvalue in
the orthogonal direction. Define the variance-contraction factor $\widetilde{\eta}_d$ along
$d\in\{x,y\}$ as the posterior-to-prior directional variance ratio:
\begin{equation}
\widetilde{\eta}_d
\triangleq
\frac{\lambda_d(\widetilde{\boldsymbol{P}}_{xy}^{+})}
{\lambda_d(\boldsymbol{P}_{xy}^{-})}
=
\frac{1}{1+\sigma_p^2\widetilde{\lambda}_d}.
\label{eq:contraction_factor}
\end{equation}
The dimensionless quantity
$\sigma_p^2\widetilde{\lambda}_d$ compares measurement information
with prior precision. When it is small,
$\widetilde{\eta}_d\approx1$ and the update changes the prior variance
little, whereas when it is large, $\widetilde{\eta}_d\approx0$ and the
measurement produces strong contraction. Without IDW,
\eqref{eq:info_2d} gives
$\eta_d=1/(1+\sigma_p^2N_d/\sigma^2)$. Thus, for
$N_y\ll N_x$, the corridor-axis variance contracts much less than the
lateral variance, particularly when
$\sigma_p^2N_y/\sigma^2\ll1$.

Under the idealized two-group weighting in~\eqref{eq:weighted_2d},
$\widetilde{\lambda}_x=\widetilde{\lambda}_y=\gamma/\sigma^2$, so
both directions have the same contraction factor,
$\widetilde{\eta}_x=\widetilde{\eta}_y
=1/(1+\sigma_p^2\gamma/\sigma^2)<1$.
Consequently, the nominal posterior variances along both horizontal directions
contract relative to the prior, removing dependence on the count ratio
$N_x/N_y$. Because $\widetilde{\boldsymbol{P}}_{xy}^{+}$ reflects the
reweighted precision model rather than reduced physical sensor noise, geometric support still remains necessary in weak directions to avoid
amplifying measurement noise when $N_y$ is very small.

% ============================================================================
% VI. EXPERIMENTAL RESULTS
% ============================================================================

% !TEX root = ../main_paper.tex
% ============================================================================
% SECTION VI: EXPERIMENTAL RESULTS
% ============================================================================
\section{Experimental Results}
\label{sec:experiments}
\subsection{Experimental Setup}
\label{subsec:setup}
\begin{figure}[!t]
\centering
\includegraphics[width=0.86\columnwidth]{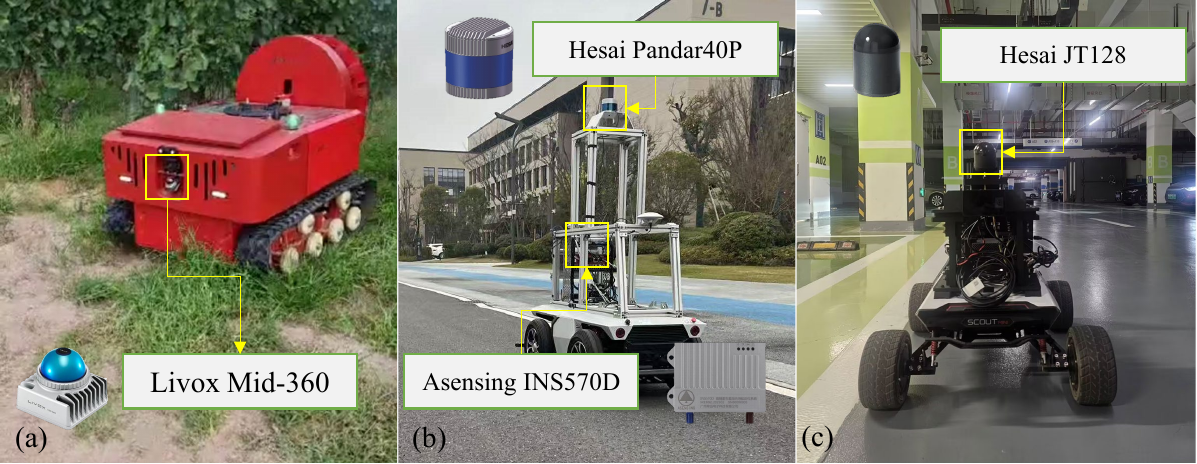}
\caption{Robotic platforms used for the self-collected datasets.}
\label{fig:self_collected_platforms}
\end{figure}

\textbf{Evaluation Sequences.} We evaluate 16 sequences across public and self-collected datasets. Public benchmarks include seven SubT-MRS~\cite{10657540} sequences (Velodyne VLP-16)---F\_U1--F\_U3 (Final\_\allowbreak Challenge\_\allowbreak UGV1--3), U\_U1--U\_U2 (Urban\_\allowbreak Challenge\_\allowbreak UGV1--2), Corridor01, and Corridor02---three GEODE~\cite{chen2026geode} sequences comprising Bridge01 and two Livox Avia tunnel sequences G\_T1--G\_T2 (tunnel1--2\_\allowbreak gamma), and two severely degenerate GNSS-denied Leap-SLAM~\cite{chen2026leap} tunnel sequences (Velodyne VLP-16), Tunnel~1 and Tunnel~3. The four self-collected sequences (Fig.~\ref{fig:self_collected_platforms}) cover Grape Orchard (Livox Mid-360 with RTK ground truth), Campus (Hesai Pandar40P with an Asensing INS570D providing IMU and RTK ground truth), and two Underground garage sequences (Hesai JT128).

\textbf{Platform.} All experiments are conducted on a desktop computer with an Intel Core i7-13700KF CPU and 64~GB RAM, running ROS Noetic on Ubuntu 20.04.

\textbf{Baselines.} We compare our methods against six open-source baselines: FAST-LIO2~\cite{xu2022fastlio2}, Faster-LIO~\cite{bai2022fasterlio}, iG-LIO~\cite{10380742}, Super-LIO~\cite{wang2025superlio}, LIO-SAM~\cite{shan2020lio}, and Adaptive-LIO~\cite{zhao2025adaptivelio} using their publicly released implementations. Because the publicly released implementations of DCReg~\cite{hu2025dcreg} and X-ICP~\cite{tuna2022xicp} focus on standalone point-cloud registration rather than a complete tightly coupled LIO system, and LA-LIO~\cite{huang2024lalio} lacks a directly runnable public LIO codebase, we integrate these three degeneracy-handling mechanisms into FAST-LIO2~\cite{xu2022fastlio2} according to their respective papers.

\textbf{Metrics.} Trajectory accuracy is measured by the root mean square of absolute pose error (APE RMSE), computed with \texttt{evo}~\cite{grupp2017evo} after SE(3) Umeyama alignment to the ground-truth TUM trajectories and averaged over three runs (errors $>50$~m are treated as failures). For the Leap-SLAM tunnel sequences~\cite{chen2026leap}, we follow the release protocol and report three-run mean start-to-end length errors against RTK portal measurements. For the self-collected Underground sequences, where the robot returns to its starting point, accuracy is evaluated by the end-to-end error between the estimated start and end positions.
\subsection{Results on the SubT-MRS and GEODE Benchmarks}
\label{subsec:superlio}
\subsubsection{Trajectory Accuracy}
Table~\ref{tab:main} reports the APE RMSE across the seven SubT-MRS and three GEODE sequences. Overall, IDW-LIO-F is the only method that ranks within the top two on all ten sequences, achieving the lowest error on seven sequences and ranking second on the remaining three. On the long structured corridors, IDW-LIO-F reaches 1.124~m on Corridor01 and 0.834~m on Corridor02, outperforming the strongest degeneracy-aware competitor (LA-LIO) by 17.2\% and 11.1\%, respectively. Its advantage is even more pronounced on GEODE. While all four degeneracy-aware competitors fail on Bridge01, IDW-LIO-F attains 17.017~m and achieves 1.099~m on G\_T2. In parallel, IDW-LIO-O completes all seven SubT-MRS sequences without failure, maintaining consistent accuracy across subterranean and corridor scenes and demonstrating the effectiveness of directional reweighting in optimization-based registration. Both LIO-SAM and IDW-LIO-O are marked unsupported on the non-repetitive solid-state Livox sequences (G\_T1, G\_T2, and Grape Orchard).

\begin{table*}[t]
\centering
\caption{APE RMSE (m) on the public SubT-MRS and GEODE benchmarks}
\label{tab:main}
\footnotesize
\setlength{\tabcolsep}{3pt}
\begin{tabular*}{\textwidth}{@{\extracolsep{\fill}}ll*{10}{c}@{}}
\toprule
 & & \multicolumn{7}{c}{SubT-MRS} & \multicolumn{3}{c}{GEODE} \\
\cmidrule(lr){3-9}\cmidrule(lr){10-12}
Type & Algorithm & F\_U1 & F\_U2 & F\_U3 & U\_U1 & U\_U2 & Corridor01 & Corridor02 & Bridge01 & G\_T1 & G\_T2 \\
\midrule
\multirow{5}{*}{\textit{\shortstack[l]{Standard\\baselines}}}
 & FAST-LIO2 & 0.532 & $\times$ & 5.838 & 0.142 & 2.254 & 1.936 & 1.706 & $\times$ & 0.232 & 8.488 \\
 & Faster-LIO & 0.422 & 0.231 & \textbf{0.357} & 0.049 & 0.645 & 4.356 & 1.638 & 28.804 & \textbf{0.142} & 7.506 \\
 & iG-LIO & 2.731 & 0.103 & 9.810 & 0.062 & 2.383 & 1.712 & 1.093 & \underline{28.475} & 0.150 & $\times$ \\
 & Super-LIO & \underline{0.347} & \underline{0.038} & 0.943 & 0.042 & 2.378 & 1.507 & 1.173 & 42.632 & 0.175 & 25.043 \\
 & LIO-SAM & 0.402 & 0.107 & 0.829 & 0.048 & 0.175 & 1.790 & 3.064 & $\times$ & --- & --- \\
\midrule
\multirow{4}{*}{\textit{\shortstack[l]{Degeneracy-\\aware}}}
 & Adaptive-LIO & 0.477 & 0.095 & 0.622 & 0.054 & \textbf{0.158} & 1.964 & 1.499 & $\times$ & $\times$ & $\times$ \\
 & DCReg & 0.479 & 0.106 & 1.445 & \underline{0.040} & 0.164 & 1.472 & 1.351 & $\times$ & 0.223 & \underline{1.811} \\
 & LA-LIO & 0.729 & $\times$ & 6.113 & 0.059 & 0.204 & \underline{1.357} & \underline{0.938} & $\times$ & 0.179 & 24.375 \\
 & X-ICP & 0.507 & $\times$ & 1.626 & 0.044 & 0.162 & 1.601 & 1.549 & $\times$ & 0.209 & 11.231 \\
\midrule
\multirow{2}{*}{\textit{Proposed}}
 & IDW-LIO-F & \textbf{0.226} & \textbf{0.035} & \underline{0.494} & \textbf{0.031} & \underline{0.161} & \textbf{1.124} & \textbf{0.834} & \textbf{17.017} & \underline{0.149} & \textbf{1.099} \\
 & IDW-LIO-O & 0.590 & 0.103 & 0.814 & 0.044 & 0.174 & 1.554 & 2.439 & $\times$ & --- & --- \\
\bottomrule
\end{tabular*}
\vspace{3pt}
\begin{minipage}{\textwidth}
\footnotesize\raggedright
Best and second-best reported results are bolded and underlined. $\times$: APE RMSE $>50$~m or reported failure. ---: unsupported (non-repetitive Livox LiDAR).
\end{minipage}
\end{table*}

% Supplied GEODE APE values before applying the >50 m failure convention:
% scene,dcreg,xicp,lalio,adaptive,ig_lio,fast_lio,faster_lio
% bridge01,3342.233,612.576,425.660,fail,28.475,943.111,28.804
% tunnel1_gamma,0.223,0.209,0.179,746.791,0.150,0.232,0.142
% tunnel2_gamma,1.811,11.231,24.375,1589.971,149.800,8.488,7.506

\subsubsection{Condition-Number Analysis on the $[x,y]$ Submatrix}
\label{subsec:condition}

To verify the numerical effect of IDW directly, we evaluate the condition number of the $2\times2$ horizontal-translation information submatrix $\boldsymbol{H}_{xy}$ (corresponding to $\boldsymbol{\Lambda}_{xy}$ under uniform weighting and $\widetilde{\boldsymbol{\Lambda}}_{xy}$ under IDW, formed by the $[x,y]$ block under the state ordering $[\phi,\theta,\psi,x,y,z]$), defined as $\kappa_{xy}=\lambda_{\max}(\boldsymbol{H}_{xy})/\lambda_{\min}(\boldsymbol{H}_{xy})$, on Corridor01, where a value closer to one indicates a more balanced distribution of horizontal information.

\begin{figure}[!t]
\centering
\includegraphics[width=0.92\columnwidth]{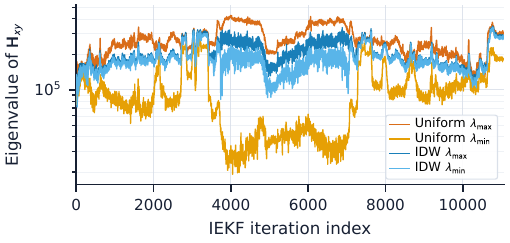}
\caption{Eigenvalues of the $2\times2$ horizontal information submatrix $\boldsymbol{H}_{xy}$ across all IEKF iteration records (up to four iterations per frame) under uniform weighting and IDW on Corridor01.}
\label{fig:cond_analysis}
\end{figure}

Fig.~\ref{fig:cond_analysis} plots the eigenvalues of $\boldsymbol{H}_{xy}$ across all IEKF iteration records (up to four iterations per frame) under uniform weighting and IDW weighting, showing that IDW markedly narrows the gap between $\lambda_{\max}$ and $\lambda_{\min}$ throughout the corridor traversal. In contrast to the per-iteration trace in Fig.~\ref{fig:cond_analysis}, the per-frame summary retains the largest $\kappa_{xy}$ within each frame across the 2,768 common frames: replacing uniform weights with IDW reduces the mean condition number from 4.602 to 1.195, the median from 2.776 to 1.062, and the maximum from 21.105 to 3.706, and lowers the condition number in 2,662 frames (96.17\%).

\subsection{Results on the Leap-SLAM Tunnel Dataset}
\label{subsec:tunnels}

Table~\ref{tab:tunnel} reports the estimated start-to-end trajectory lengths and absolute errors on the severely degenerate Leap-SLAM Tunnel~1 and Tunnel~3 sequences~\cite{chen2026leap}. Among all methods, IDW-LIO-F achieves the lowest error on both sequences.

\begin{figure*}[!t]
\centering
\includegraphics[width=\textwidth]{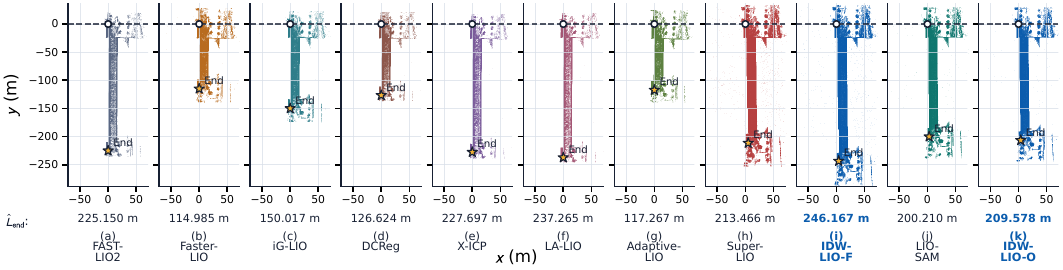}
\caption{Reconstructed Tunnel~1 maps ($x$--$y$ projection; lowest-error of three runs). $\hat{L}_{\rm end}$ denotes estimated start-to-end distance, with circles and stars marking origin and endpoint.}
\label{fig:tunnel1_maps}
\end{figure*}

On Tunnel~1, IDW-LIO-F reduces the start-to-end error to 1.320~m, while IDW-LIO-O reduces it to 41.106~m. Fig.~\ref{fig:tunnel1_maps} provides a qualitative comparison of reconstructed Tunnel~1 maps. Among the displayed runs, IDW-LIO-F reaches an estimated start-to-end distance of 246.167~m, closest to the 247.21~m RTK reference.

Tunnel~3 contains few distinctive objects and is dominated by repetitive walls, causing severe degeneracy. For LIO-SAM and IDW-LIO-O, the estimated trajectory and reconstructed map diverge, leaving no reliable start-to-end distance. Among the methods that return a trajectory, all start-to-end errors exceed 42\% of the ground-truth length. IDW-LIO-F nevertheless achieves the lowest error.

\begin{table}[t]
\centering
\caption{Estimated start-to-end length and absolute error on the Leap-SLAM sequences}
\label{tab:tunnel}
\footnotesize
\setlength{\tabcolsep}{2.5pt}
% CSV mapping: leap_1_001 -> Tunnel 1; leap_1 -> Tunnel 3.
\begin{tabular*}{\columnwidth}{@{\extracolsep{\fill}}llcccc@{}}
\toprule
 & & \multicolumn{2}{c}{Tunnel~1 (247.21~m)} & \multicolumn{2}{c}{Tunnel~3 (207.96~m)} \\
\cmidrule(lr){3-4}\cmidrule(lr){5-6}
Type & Algorithm & Est (m) & Err (m) & Est (m) & Err (m) \\
\midrule
\multirow{5}{*}{\textit{\shortstack[l]{Standard\\baselines}}}
 & FAST-LIO2 & 205.483 & 41.727 & 91.481 & 116.479 \\
 & Faster-LIO & 113.225 & 133.985 & 112.985 & \underline{94.975} \\
 & iG-LIO & 120.139 & 127.071 & 93.561 & 114.399 \\
 & Super-LIO & 177.200 & 70.010 & 94.561 & 113.399 \\
 & LIO-SAM & 191.588 & 55.622 & $\times$ & $\times$ \\
\midrule
\multirow{4}{*}{\textit{\shortstack[l]{Degeneracy-\\aware}}}
 & Adaptive-LIO & 117.257 & 129.953 & 57.762 & 150.198 \\
 & DCReg & 110.407 & 136.803 & 79.895 & 128.065 \\
 & LA-LIO & 236.746 & \underline{10.464} & 57.703 & 150.257 \\
 & X-ICP & 208.540 & 38.670 & 57.026 & 150.934 \\
\midrule
\multirow{2}{*}{\textit{Proposed}}
 & IDW-LIO-F & 245.890 & \textbf{1.320} & 119.162 & \textbf{88.798} \\
 & IDW-LIO-O & 206.104 & 41.106 & $\times$ & $\times$ \\
\bottomrule
\end{tabular*}
\vspace{3pt}
\begin{minipage}{\columnwidth}
\footnotesize\raggedright
 Best and second-best errors are bolded and underlined. $\times$: trajectory and map divergence.
\end{minipage}
\end{table}
\subsection{Results on the Self-Collected Dataset}
\label{subsec:self_collected}
\begin{figure*}[!t]
\centering
\includegraphics[width=0.84\textwidth]{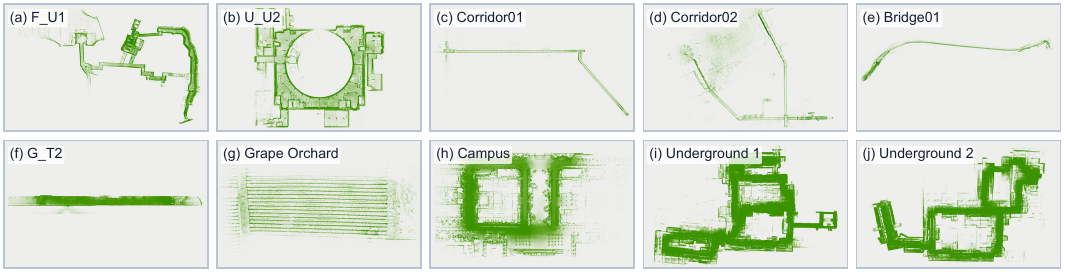}
\caption{Representative point-cloud maps reconstructed by IDW-LIO-F across the evaluated benchmarks and self-collected sequences.}
\label{fig:pointcloud_maps}
\end{figure*}

Finally, we evaluate the methods on Grape Orchard, Campus, Underground~1, and Underground~2. Representative point-cloud maps reconstructed by IDW-LIO-F across the SubT-MRS, GEODE, and self-collected sequences are presented in Fig.~\ref{fig:pointcloud_maps}. As shown in Table~\ref{tab:self_collected}, the proposed methods achieve the lowest errors across all four self-collected sequences. Specifically, IDW-LIO-F achieves the lowest APE RMSE on both Grape Orchard and Campus, while maintaining low end-to-end errors of 3.376~m on Underground~1 and 5.262~m on Underground~2. On Underground~1 and Underground~2, IDW-LIO-O attains the lowest reported end-to-end errors of 3.282~m and 3.681~m, and yields 0.618~m APE RMSE on Campus.

\begin{table}[!t]
\centering
\caption{Trajectory errors (m) on the self-collected datasets}
\label{tab:self_collected}
\footnotesize
\setlength{\tabcolsep}{2.5pt}
\begin{tabular*}{\columnwidth}{@{\extracolsep{\fill}}llcccc@{}}
\toprule
 & & \multicolumn{2}{c}{APE RMSE} & \multicolumn{2}{c}{End-to-end error} \\
\cmidrule(lr){3-4}\cmidrule(lr){5-6}
Type & Algorithm & Orchard & Campus & U1 & U2 \\
\midrule
\multirow{5}{*}{\textit{\shortstack[l]{Standard\\baselines}}}
 & FAST-LIO2 & $\times$ & 0.303 & 14.768 & 18.010 \\
 & Faster-LIO & $\times$ & \underline{0.289} & 27.535 & 15.444 \\
 & iG-LIO & $\times$ & $\times$ & 42.888 & 21.400 \\
 & Super-LIO & \underline{0.279} & 0.296 & 5.327 & 5.796 \\
 & LIO-SAM & --- & 0.626 & \underline{3.320} & \underline{3.967} \\
\midrule
\multirow{4}{*}{\textit{\shortstack[l]{Degeneracy-\\aware}}}
 & Adaptive-LIO & 4.481 & 1.252 & 24.374 & 55.047 \\
 & DCReg & 7.008 & 0.311 & 15.594 & 18.717 \\
 & LA-LIO & $\times$ & 0.300 & $\times$ & 18.121 \\
 & X-ICP & $\times$ & 0.300 & 21.327 & 17.892 \\
\midrule
\multirow{2}{*}{\textit{Proposed}}
 & IDW-LIO-F & \textbf{0.232} & \textbf{0.285} & 3.376 & 5.262 \\
 & IDW-LIO-O & --- & 0.618 & \textbf{3.282} & \textbf{3.681} \\
\bottomrule
\end{tabular*}
\vspace{3pt}
\begin{minipage}{\columnwidth}
\footnotesize\raggedright
Orchard, U1, and U2 denote Grape Orchard, Underground~1, and Underground~2. Best and second-best results are bolded and underlined. $\times$: APE RMSE $>50$~m or reported failure. ---: unsupported.
\end{minipage}
\end{table}

\subsection{Ablation Study}
\label{subsec:ablation}

We evaluate the contributions of voxel processing, soft voting, and total-weight normalization on Corridor01, F\_U1, and Bridge01, with results summarized in Table~\ref{tab:ablation}. Compared with the baseline, the full IDW-LIO-F reduces the APE RMSE from 1.507 to 1.124~m on Corridor01, from 0.347 to 0.226~m on F\_U1, and from 42.632 to 17.017~m on Bridge01.

All three components contribute consistently across all evaluated environments. Total-weight normalization is the most critical. Removing it causes the largest degradation on every sequence, raising the APE RMSE to 1.324~m on Corridor01, 31.874~m on Bridge01, and 0.542~m on F\_U1---exceeding the baseline by 56.2\%---because unnormalized weights distort the overall information scale relative to the inertial prior. Removing soft voting increases the error to 1.292~m, 0.290~m, and 19.634~m, respectively, confirming that continuous angular density estimation mitigates hard-binning quantization sensitivity. Removing voxel processing similarly degrades accuracy across all three sequences, increasing the error to 1.183~m on Corridor01, 0.258~m on F\_U1, and 19.896~m on Bridge01, showing the consistent benefit of subvoxel normal estimation.

\begin{table}[t]
\centering
\caption{Ablation study (APE RMSE in m)}
\label{tab:ablation}
\footnotesize
\setlength{\tabcolsep}{4pt}
\begin{tabular*}{\columnwidth}{@{\extracolsep{\fill}}lccc@{}}
\toprule
Configuration & Corridor01 & F\_U1 & Bridge01 \\
\midrule
IDW-LIO-F & \textbf{1.124} & \textbf{0.226} & \textbf{17.017} \\
w/o voxel processing & 1.183 & 0.258 & 19.896 \\
w/o soft voting & 1.292 & 0.290 & 19.634 \\
w/o normalization & 1.324 & 0.542 & 31.874 \\
Baseline & 1.507 & 0.347 & 42.632 \\
\bottomrule
\end{tabular*}
\end{table}

\subsection{Runtime}
\label{subsec:runtime}

\begin{figure}[t]
\centering
\includegraphics[width=0.92\columnwidth]{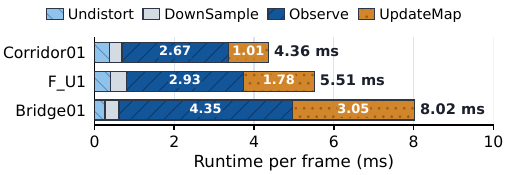}
\caption{Average per-frame runtime breakdown of IDW-LIO-F.}
\label{fig:runtime}
\end{figure}

Fig.~\ref{fig:runtime} reports the average per-frame runtime breakdown of IDW-LIO-F on three representative sequences. The mean total runtime per frame is 4.36~ms on Corridor01, 5.51~ms on F\_U1, and 8.02~ms on Bridge01, corresponding to processing rates of 229.4, 181.5, and 124.7~Hz, respectively. All three cases remain well below a 100~ms scan period, confirming real-time operation. Across all sequences, preprocessing stays lightweight. Undistort takes 0.26--0.39~ms and DownSample takes 0.32--0.41~ms. Most cost lies in Observe for correspondence search, IDW reweighting, and IEKF updates, and in UpdateMap for incremental voxel-map maintenance; together they account for 84.2\%--92.4\% of total runtime.

\subsection{Limitations}
\label{subsec:limitations}

IDW rebalances existing point-to-plane constraints but cannot restore
unobserved directions. Its horizontal normal projection does not address
vertical information imbalance, so $z$-axis drift may accumulate, while gains
remain limited in already balanced scenes. Future work will investigate joint
horizontal--vertical reweighting and anisotropy-conditioned activation.

% ============================================================================
% VII. CONCLUSION
% ============================================================================

% !TEX root = ../main_paper.tex
% ============================================================================
% SECTION VII: CONCLUSION
% ============================================================================

\section{Conclusion}
\label{sec:conclusion}

In this paper, we presented IDW-LIO, an inverse-density-weighted LiDAR--inertial odometry framework for horizontal information-imbalance scenarios with sparse yet nonzero directional support. By reweighting the point-to-plane information metric via dual-direction soft voting and total-weight normalization, IDW unifies optimization-based (IDW-LIO-O) and filter-based (IDW-LIO-F) estimation, complemented by a subvoxel-statistics normal estimator for IDW-LIO-F. Theoretical analysis and evaluations across 16 public and self-collected sequences confirm that IDW-LIO improves horizontal conditioning and trajectory accuracy.

% ============================================================================
% REFERENCES
% ============================================================================

% References flow naturally into the left column of the final page so all eight
% author biographies balance cleanly across both columns within 10 pages.
\bibliographystyle{Bibliography/IEEEtranTIE}
\bibliography{references}

% ============================================================================
% AUTHOR BIOGRAPHIES (Required for IEEE TIE Regular Paper submissions)
% ============================================================================
\makeatletter
\def\@IEEEBIOskipN{0.8\baselineskip}
\makeatother

\begin{IEEEbiography}[{\includegraphics[width=1in,height=1.25in,clip,keepaspectratio]{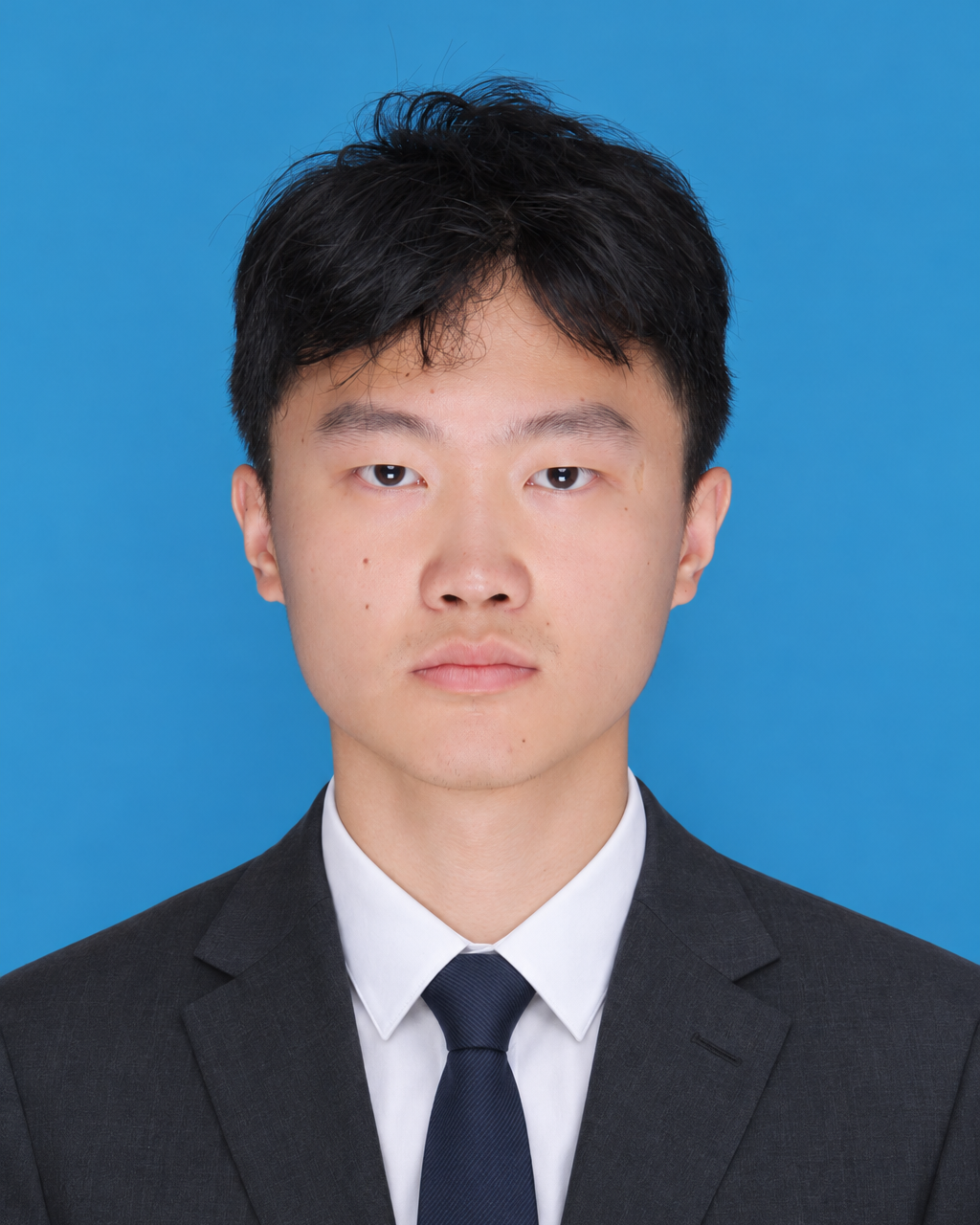}}]
{Zhichao Gou}
received the bachelor's degree in agricultural mechanization and automation from the School of Agricultural Engineering, Jiangsu University, in 2023, and the master's degree in agricultural electrification and automation from the College of Biosystems Engineering and Food Science, Zhejiang University, in 2026.

Gou is currently a Research Assistant at the Hangzhou Global Innovation and Technology Center of Zhejiang University (ZJU-HIC), with research interests in localization and perception for intelligent vehicles and mobile robots.
\end{IEEEbiography}
\begin{IEEEbiography}[{\includegraphics[width=1in,height=1.25in,clip,keepaspectratio]{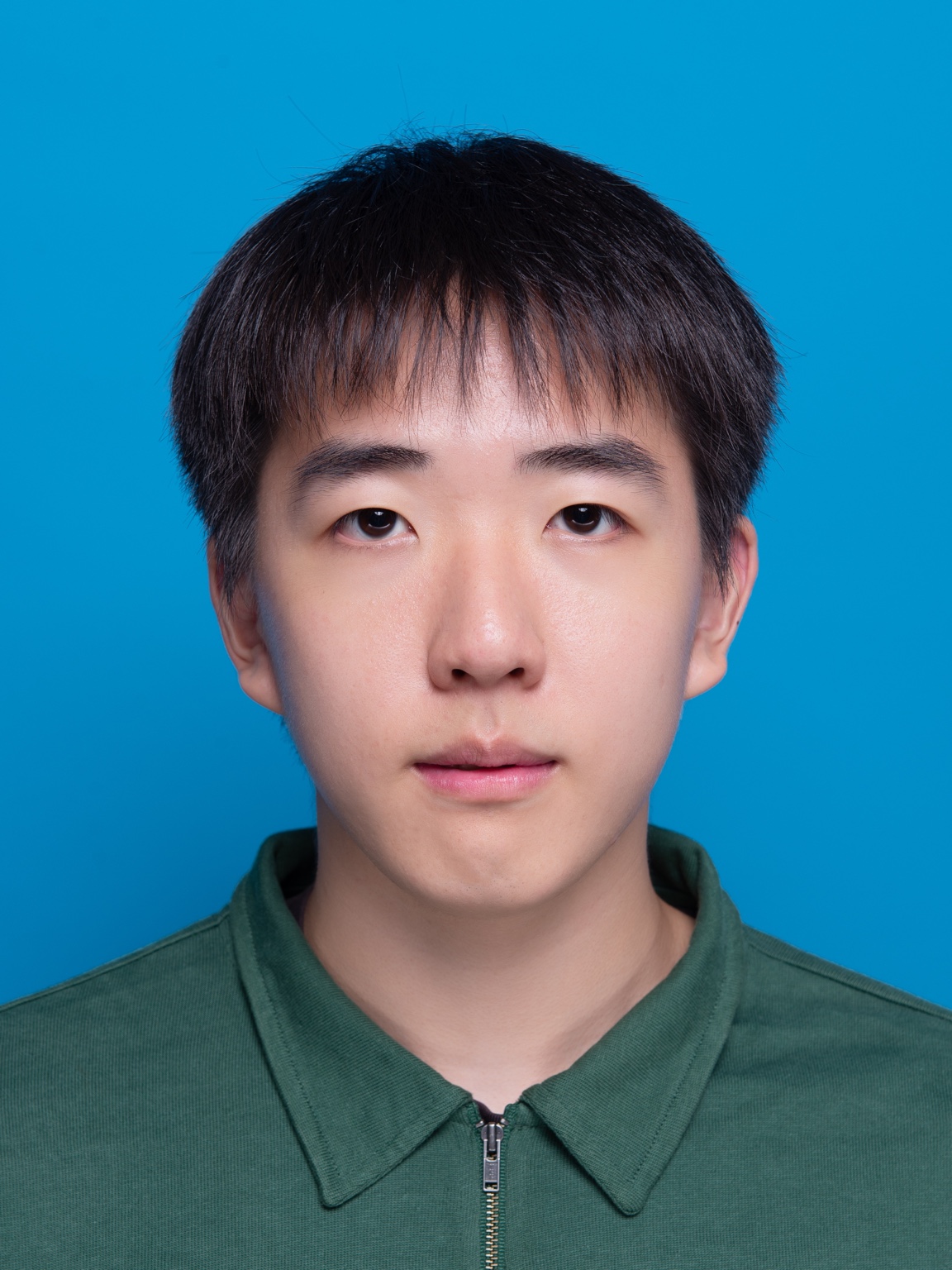}}]
{Mingyuan Wang}
received the bachelor's degree in intelligent manufacturing engineering from the School of Mechanical Engineering, Hangzhou Dianzi University, in 2026. He is currently pursuing the master's degree in mechanical engineering at the College of Biosystems Engineering and Food Science, Zhejiang University.

His research interests include multi-sensor fusion for robot localization, mapping, and autonomous navigation.
\end{IEEEbiography}
\begin{IEEEbiography}[{\includegraphics[width=1in,height=1.25in,clip,keepaspectratio]{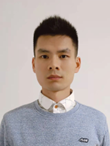}}]
{Fangtai Guo}
received the B.S. degree in mechatronic engineering from China University of Mining and Technology, in 2015, and the Ph.D. degree in mechanical design and theory from Zhejiang University, in 2021.

He is currently with Zhejiang Lab, Hangzhou, China. His research interests include large language models, human--robot interaction, and human action recognition.
\end{IEEEbiography}
\begin{IEEEbiography}[{\includegraphics[width=1in,height=1.25in,clip,keepaspectratio]{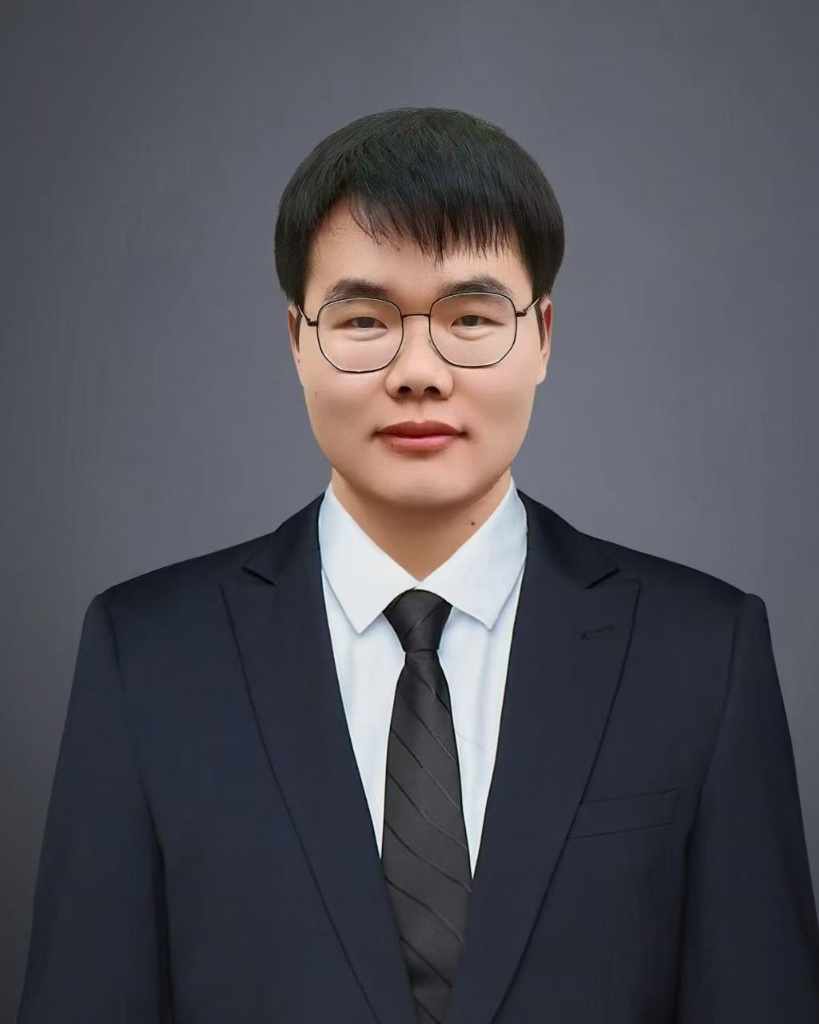}}]
{Wenwu Lu}
received the master's degree in mechanical engineering from Zhejiang Sci-Tech University, Hangzhou, China, in 2024. After graduation, he worked as an engineer before beginning his doctoral studies. He is currently pursuing the Ph.D. degree at Zhejiang University, Hangzhou, China.

His research interests include agricultural robotics, the design, modeling, and control of robotic manipulators for fruit harvesting, and autonomous navigation for agricultural robots.
\end{IEEEbiography}
\begin{IEEEbiography}[{\includegraphics[width=1in,height=1.25in,clip,keepaspectratio]{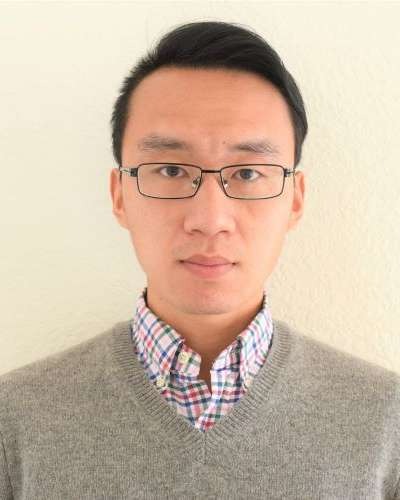}}]
{Chen Peng}
received the B.E. degree in mechanical engineering and automation from Hohai University, China, in 2012, the M.S. degree from the Ocean College, Zhejiang University, China, in 2015, and the Ph.D. degree in mechanical and aerospace engineering from the University of California, Davis, CA, USA, in 2021.

From 2021 to 2022, he was a Postdoctoral Scholar with the Department of Biological and Agricultural Engineering, University of California, Davis. Since 2023, he has been a Research Fellow with the Hangzhou Global Innovation and Technology Center of Zhejiang University (ZJU-HIC), and an affiliated researcher with the College of Biosystems Engineering and Food Science. His research interests include agricultural robotics, mobile-robot navigation in orchards and facilities, multi-robot scheduling, planning and control, and automated fruit harvesting.
\end{IEEEbiography}
\begin{IEEEbiography}[{\includegraphics[width=1in,height=1.25in,clip,keepaspectratio]{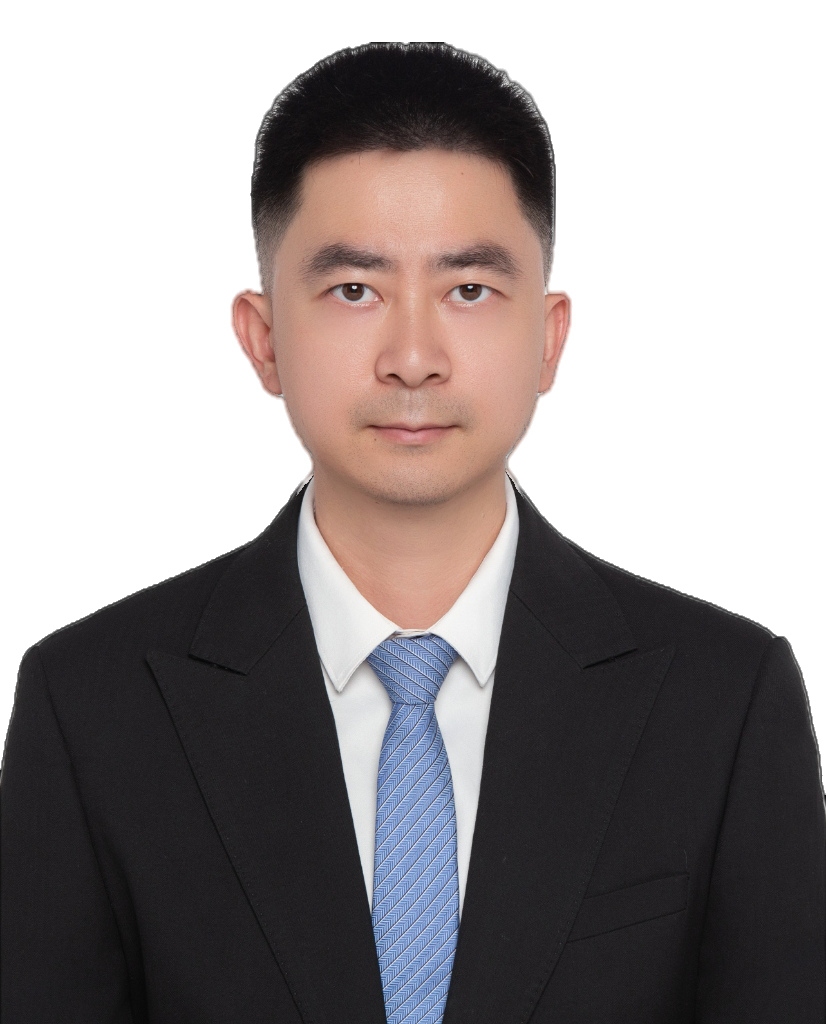}}]
{Jie Ding}
received the master's degree in agricultural mechanization engineering from Henan University of Science and Technology, in 2012. He spent nearly a decade at Zoomlion, eventually leading the Electrical Department of its Agricultural Machinery Division.

In 2021, he co-founded Shenzhen Murobotix Technology Co., Ltd. as Vice President. In 2023, he founded Qingdao VitalTech Intelligent Technology Co., Ltd., where he serves as Chairman and CTO. Under his leadership, the company has developed multiple autonomous agricultural robots and raised tens of millions of yuan, earning several national and industry competition awards in 2024 and 2025. His work focuses on agricultural robotics and autonomous and electric farm machinery.
\end{IEEEbiography}
\begin{IEEEbiography}[{\includegraphics[width=1in,height=1.25in,clip,keepaspectratio]{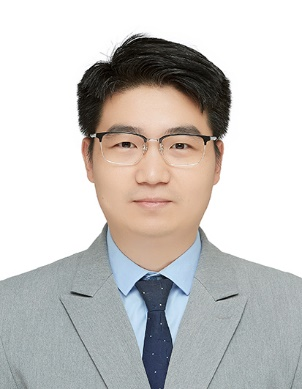}}]
{Xuebo Zhang} (Senior Member, IEEE) received the B.S. degree in automation from Tianjin University, Tianjin, China, in 2006, and the Ph.D. degree in control theory and control engineering from Nankai University, Tianjin, China, in 2011.

He is currently a Professor with the Institute of Robotics and Automatic Information System and also the Tianjin Key Laboratory of Intelligent Robotics, Nankai University. His research interests include mobile robotics, motion planning, visual servoing, SLAM, reinforcement learning, and game theory. Dr. Zhang is a Technical Editor for \emph{IEEE/ASME Transactions on Mechatronics} and an Associate Editor for \emph{ASME Journal of Dynamic Systems, Measurement, and Control}.
\end{IEEEbiography}
\begin{IEEEbiography}[{\includegraphics[width=1in,height=1.25in,clip,keepaspectratio]{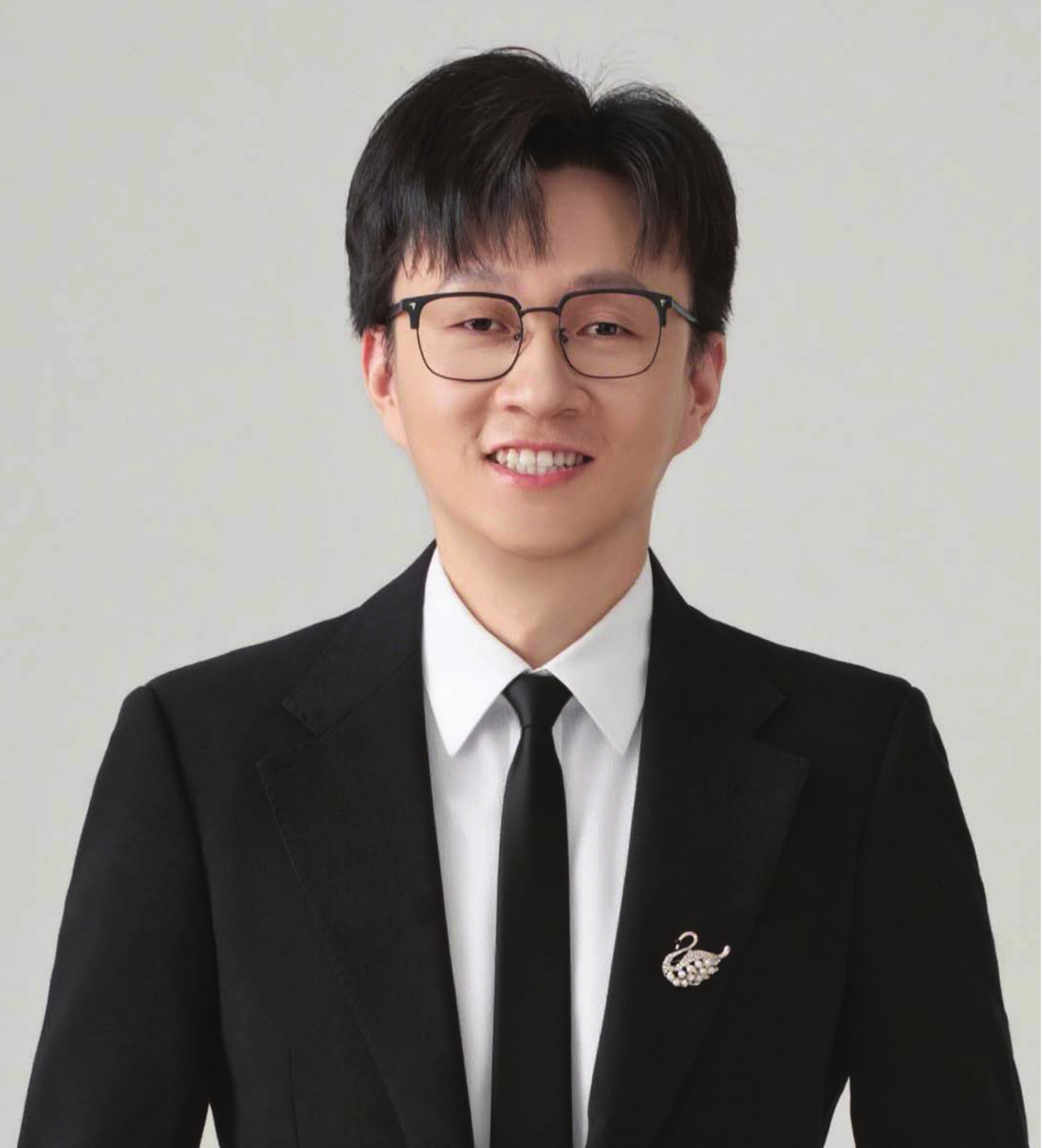}}]
{Haiming Gao} (Member, IEEE) received the B.S. degree in mechanical engineering and automation from Hohai University in 2015, and the Ph.D. degree in control science and engineering from Nankai University in 2020.

From July 2020 to July 2021, he worked as a Senior Algorithm Engineer in IAS BU (Huawei Intelligent Automotive Solution). From July 2021 to February 2025, he was a research scientist (Associate Professor) with Zhejiang Lab. Currently, he is a Principal Investigator at the Hangzhou Global Innovation and Technology Center of Zhejiang University (ZJU-HIC). His research interests include localization and perception for intelligent vehicles and mobile robots.
\end{IEEEbiography}

% Keep the biography near the references; place remaining stretch below it.
\vfill

\end{document}